\documentclass[10pt,twocolumn,letterpaper]{article}

\usepackage[pagenumbers]{cvpr} 

\makeatletter
\@ifpackageloaded{lineno}{%
  \IfFormatAtLeastTF{2025-06-01}{%
    \RemoveFromHook{build/column/before}[lineno]%
    \AddToHook{build/column/after}[lineno-fix]{%
      \setbox\@outputbox\vbox{%
        \boxmaxdepth\@maxdepth
        \protected@write\@auxout{}{%
          \string\def\string\@LN@column{\if@firstcolumn1\else2\fi}%
        }%
        \box\@outputbox
      }%
    }%
  }{}%
}{}
\makeatother

\definecolor{cvprblue}{rgb}{0.21,0.49,0.74}
\usepackage[pagebackref,breaklinks,colorlinks,allcolors=cvprblue]{hyperref}

\usepackage{graphicx}
\usepackage{xcolor}
\usepackage{colortbl}
\usepackage{booktabs}
\usepackage{multirow}
\usepackage{array}
\usepackage{textcomp}
\usepackage{amssymb}
\usepackage{algorithm}
\usepackage{algpseudocode}
\usepackage{caption}
\usepackage{hyperref}
\usepackage{url}

\definecolor{mylink}{RGB}{235, 85, 60}
\definecolor{mainblue}{RGB}{21, 61, 131}
\definecolor{lightblue}{RGB}{98, 139, 190}
\definecolor{bestbg}{RGB}{198, 219, 239}
\definecolor{secondbg}{RGB}{232, 241, 250}
\newcommand{\metric}[2]{#1$_{\textcolor{gray}{\scriptstyle\pm#2}}$}
\newcommand{\metricbl}[2]{\textcolor{mainblue}{#1}$_{\textcolor{lightblue}{\scriptstyle\pm#2}}$}
\newcommand{\metricblbold}[1]{\textbf{\textcolor{mainblue}{#1}}}
\newcommand{\bestkey}[1]{{\setlength{\fboxsep}{1.5pt}\colorbox{bestbg}{#1}}}
\newcommand{\secondkey}[1]{{\setlength{\fboxsep}{1.5pt}\colorbox{secondbg}{#1}}}

\title{MINT: Modality-Interaction Transition Matching \\ for Multimodal Dataset Distillation}

\author{Anqi Zhao$^{1}$ \space\space\space\space Xin Zhang$^{2}$ \space\space\space\space  Wen Li$^{1}$\thanks{The corresponding author}\space\space\space\space  Lixin Duan$^{1}$ \space\space\space\space Joey Tianyi Zhou$^{3}$ \space\space\space\space
\\
$^{1}$School of Computer Science and Engineering, University of Electronic Science and Technology of China \\
$^{2}$Institute of Advanced Intelligence and Computing, Agency for Science, Technology and Research (A*STAR)\\
$^{3}$Singapore Management University\\
{\tt\small \{zhaoanqiii, liwenbnu, lxduan\}@gmail.com,}
{\tt\small \{zhangx7\}@a-star.edu.sg,}
{\tt\small \{tyzhou\}@smu.edu.sg}
}

\begin{document}
\maketitle
\begin{abstract}

Multimodal Dataset Distillation (MDD) compresses a large image-text corpus into a few synthetic pairs that retain its training utility for cross-modal learning.
Leading trajectory-based MDD methods reproduce real-data training dynamics by matching the image and text projectors through separate parameter distances.
However, we observe that students with comparable parameter-matching errors can induce markedly different changes in image-text relations.
We term this a \emph{parameter--relation mismatch}: parameter error alone does not reliably indicate how well teacher-induced relation changes are preserved.
This mismatch arises because image-text similarity depends jointly on both projectors, whereas separate parameter distances do not explicitly account for the combined effects of their errors.
To address this mismatch, we propose \textbf{M}odality-\textbf{INT}eraction transition matching (\textbf{MINT}), which retains full-head parameter matching while aligning the directions of teacher and student changes in a cross-modal interaction proxy.
This complementary supervision encourages synthetic pairs to better preserve the relation changes induced by real-data training.
We further average stage-aligned expert checkpoints to improve target reliability and introduce Synchronous Hyperspherical Mixup to enrich student training signals.
Experiments on Flickr30K and MS-COCO demonstrate improved relation alignment and retrieval performance across distillation budgets.
With only 100 synthetic pairs on MS-COCO, MINT surpasses the strongest baseline by 6.4 and 5.1 percentage points on IR@10 and TR@10, respectively.

\end{abstract}
    
\section{Introduction}
\label{sec:intro}

\begin{figure}[t]
  \centering
  \includegraphics[width=\linewidth]{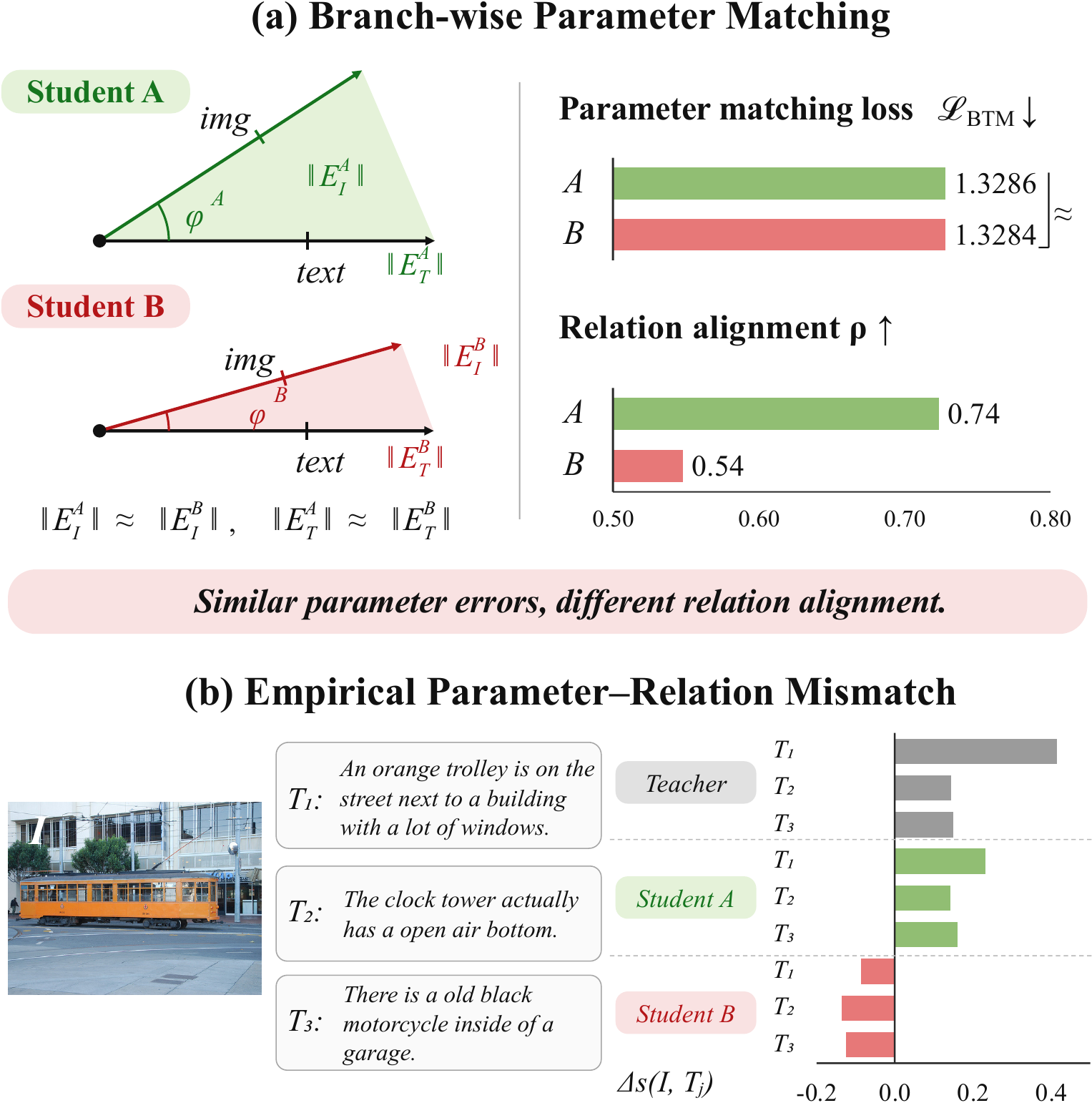}

\caption{\textbf{Parameter--relation mismatch in multimodal trajectory matching.}
\textbf{(a)} Students with comparable branch-wise parameter errors achieve nearly identical parameter-matching losses but markedly different alignment with teacher-induced relation changes.
\textbf{(b)} A representative example illustrates this mismatch: Student A more closely reproduces the teacher's image-text similarity changes $\Delta s(I,T_j)$ than Student B.}
\label{fig:motivation}

\end{figure}

Vision-language models derive much of their cross-modal ability from training on
image-text corpora of ever-growing scale~\citep{schuhmann2022laion, zhang2025beehighqualitycorpusfullstack}.
Storing and repeatedly processing these corpora makes model training costly~\citep{sorscher2022beyond, hoffmann2022training}.
Dataset distillation (DD) addresses this cost by replacing a large dataset with a small synthetic set optimized to retain its training utility~\citep{wang2018dataset_arxiv2018}.
While DD has matured on unimodal vision benchmarks
\citep{zhao2020dataset_iclr2021, cazenavette2022dataset_cvpr2022, cui2023scaling}, its extension to vision-language data is considerably less developed. Different from unimodal compression, MDD must also retain the learning effects that shape relations between images and texts.

Leading MDD methods build on bi-trajectory matching (BTM)~\citep{wu2024visionlanguage}, which optimizes synthetic pairs to reproduce parameter updates induced by real data in the image and text branches separately. Subsequent work enriches image-text similarity supervision \cite{xu2024lors}, mitigates modality collapse through representation blending \cite{zhang2025modalitycollapserepresentationsblending_arxiv2025}, and refines which teacher segments are matched \cite{guo2026multimodal,qiasynchronous}.
These advances strengthen trajectory-based distillation, while their matching objective continues to compare the two branches through separate parameter distances.
This raises a key question: \textit{do students with similar parameter errors reproduce the teacher's relation changes equally well?}

To examine this question, we initialize students from the same teacher checkpoint and compare their parameter-matching errors with their preservation of teacher-induced image-text relation changes.
As shown in Fig.~\ref{fig:motivation}(a), students with similar branch-wise parameter errors exhibit nearly identical parameter-matching losses but markedly different relation alignment with the teacher.
Fig.~\ref{fig:motivation}(b) further illustrates this discrepancy through a concrete example, where the two students induce different image-text similarity changes on the same image-text pairs.
We refer to this discrepancy as a \textit{parameter--relation mismatch}: parameter error alone does not reliably indicate how well teacher-induced cross-modal relation changes are preserved. Additional quantitative analysis of the parameter--relation mismatch is provided in Appendix~\ref{app:more_mismatch}.

Recognizing this limitation, we propose \textbf{M}odality-\textbf{INT}eraction transition matching (\textbf{MINT}), a framework that complements conventional trajectory matching with explicit supervision on cross-modal interaction changes.
We first analyze how projector errors jointly affect image-text relations, an interaction that separate branch-wise parameter distances do not explicitly measure.
Motivated by this analysis, we construct a cross-modal interaction proxy from the bilinear composition of the two projectors.
MINT retains full-head parameter matching and additionally aligns the directions of teacher- and student-induced proxy transitions from a shared starting checkpoint.
This complementary interaction-level guidance helps synthetic pairs better preserve teacher-induced changes in image-text relations.

To make interaction-transition matching more effective, we further improve the reliability of teacher targets
and enrich the training signals available to the student. Specifically, stage-aligned teacher refinement
averages corresponding checkpoints across multiple expert trajectories to provide a more reliable supervision target.
Synchronous Hyperspherical Mixup(SHM) interpolates paired image and text embeddings on the normalized hypersphere using shared mixing partners and coefficients, enriching the angular training signals during student optimization.

Experiments on Flickr30K and MS-COCO demonstrate strong retrieval gains, especially at small distillation budgets. Under the 100-pair budget on MS-COCO, MINT improves IR@10 and TR@10 over the strongest compared baseline by 6.4 and 5.1 percentage points, respectively.

Our main contributions are summarized as follows:
\begin{itemize}
    \item We identify and analyze a parameter–relation mismatch in trajectory-based MDD: comparable parameter errors can correspond to markedly different levels of alignment with teacher-induced image-text relation changes.
\item We propose MINT, which complements full-head parameter matching with directional supervision on cross-modal interaction transitions. Stage-aligned teacher refinement and SHM support this objective by refining supervision targets and enriching angular training signals.
    \item Experiments on Flickr30K and MS-COCO demonstrate the effectiveness of the framework, while component ablations show additional retrieval gains from guidance based on the interaction proxy.
\end{itemize}

\section{Preliminaries}
\label{sec:Preliminaries}

\begin{figure*}[t]
  \centering
  \includegraphics[width=0.95\linewidth]{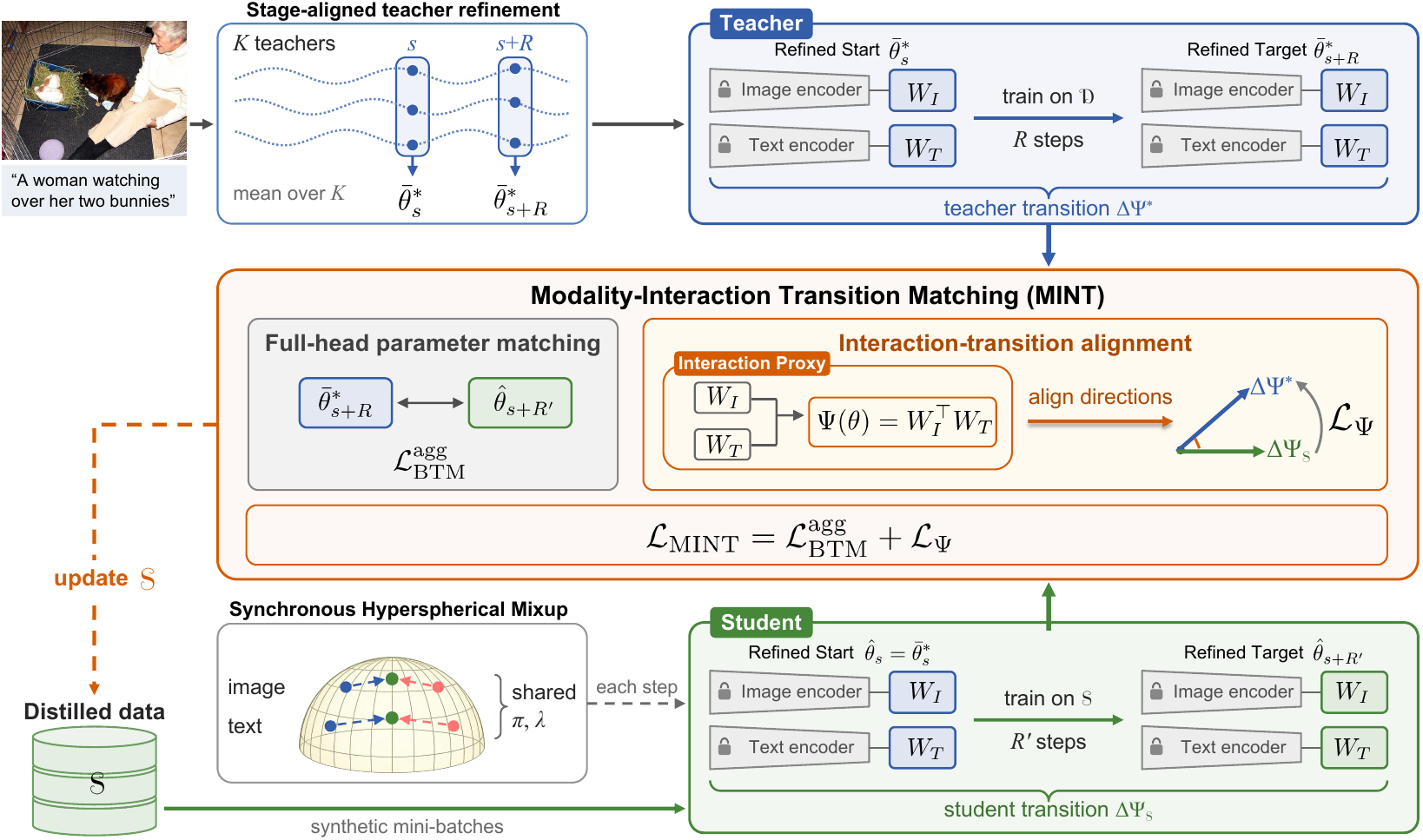}
\caption{Overview of the proposed MINT framework. We aggregate stage-aligned checkpoints from multiple expert trajectories to refine teacher supervision. The student is trained using Synchronous Hyperspherical Mixup with shared permutations and mixing coefficients across modalities. Full-head parameter matching and modality-interaction transition alignment jointly optimize the distilled data to reproduce real-data optimization dynamics and better preserve cross-modal relation changes.}
  \label{fig:pipeline}
\end{figure*}

\subsection{Image-Text Contrastive Learning.}
Image-text contrastive learning aims to align visual and textual semantics in a shared embedding space using a bidirectional contrastive objective~\citep{radford2021learning_icml2021}. Given a dataset of paired image-text samples $\mathcal{D}=\{(x_i,t_i)\}_{i=1}^{N}$, an image encoder $f_I$ and a text encoder $f_T$ first extract modality-specific representations $h_i^I=f_I(x_i)$ and $h_i^T=f_T(t_i)$, respectively. The resulting representations are then mapped into a shared space by modality-specific projection heads $g_I(\cdot;\theta_I)$ and $g_T(\cdot;\theta_T)$. After $\ell_2$ normalization, the projected embeddings are given by $z_i^I=g_I(h_i^I;\theta_I)/\|g_I(h_i^I;\theta_I)\|_2$ and $z_i^T=g_T(h_i^T;\theta_T)/\|g_T(h_i^T;\theta_T)\|_2$. The semantic correspondence between image $x_i$ and text $t_j$ is measured by their cosine similarity $s_{ij}={z_i^I}^{\top}z_j^T$. Given a mini-batch of $B$ paired samples, the model is optimized using the bidirectional InfoNCE loss:
\begin{equation}
\begin{aligned}
\mathcal{L}_{\mathrm{NCE}}
=
-\frac{1}{2B}
\sum_{i=1}^{B}
\Bigg[
&\log
\frac{\exp(s_{ii}/\tau)}
{\sum_{j=1}^{B}\exp(s_{ij}/\tau)}
\\
&+
\log
\frac{\exp(s_{ii}/\tau)}
{\sum_{j=1}^{B}\exp(s_{ji}/\tau)}
\Bigg],
\end{aligned}
\label{eq:infonce}
\end{equation}
where $\tau$ is the temperature parameter. The first and second terms correspond to image-to-text and text-to-image contrastive learning, respectively.

\subsection{Multimodal Dataset Distillation.}
Multimodal Dataset Distillation (MDD) aims to compress a large image-text dataset $\mathcal{D}=\{(x_i,t_i)\}_{i=1}^{N}$ into a much smaller synthetic dataset $\mathcal{S}=\{(\tilde{x}_i,\tilde{t}_i)\}_{i=1}^{M}$, where $M\ll N$, such that a model trained solely on $\mathcal{S}$ achieves image-text alignment and retrieval performance comparable to one trained on $\mathcal{D}$. Let $\theta_{\mathcal{S}}$ denote the model parameters obtained by training on the synthetic dataset. The MDD objective can be formulated as the following bi-level optimization:
\begin{equation}
\mathcal{S}^{*}
=
\arg\min_{\mathcal{S}}
\mathcal{L}_{\mathcal{D}}(\theta_{\mathcal{S}})
\quad
\mathrm{s.t.}
\quad
\theta_{\mathcal{S}}
=
\arg\min_{\theta}
\mathcal{L}_{\mathcal{S}}(\theta),
\label{eq:mdd}
\end{equation}
where $\mathcal{L}_{\mathcal{S}}$ and $\mathcal{L}_{\mathcal{D}}$ denote the contrastive objectives evaluated on the synthetic and real datasets, respectively. The inner optimization trains a multimodal model on $\mathcal{S}$, while the outer optimization updates the synthetic image-text pairs according to the model's performance on $\mathcal{D}$. Therefore, the goal of MDD is to preserve the cross-modal training utility of the original dataset with substantially fewer image-text pairs.
Leading MDD methods build on trajectory matching, which optimizes synthetic pairs to reproduce the training dynamics induced by real data~\citep{wu2024visionlanguage,xu2024lors,zhang2025modalitycollapserepresentationsblending_arxiv2025}. Beyond this dominant paradigm, recent studies have explored alternative approaches based on feature-statistics matching~\citep{lee2026covmatch,jeong2026multimodal,bo2026efficient} and generative models~\citep{zhao2025efficient,choi2026multimodal}. A comprehensive discussion of the broader MDD literature is provided in Appendix~\ref{app:related_work}.

\subsection{Bi-Trajectory Matching}

Matching Training Trajectories (MTT) constructs synthetic datasets by reproducing the optimization trajectories of models trained on real data~\cite{cazenavette2022dataset_cvpr2022}. Its multimodal extension, bi-trajectory matching
(BTM), jointly trains the image and text branches using contrastive learning and matches their parameter trajectories~\cite{wu2024visionlanguage}. Following RepBlend~\cite{zhang2025modalitycollapserepresentationsblending_arxiv2025}, we adopt projection-head trajectory matching, where the pretrained image and text encoders are frozen and only their projection heads are optimized.

Let $\mathcal{T}^*=\{\theta_t^*\}_{t=0}^{T}$ denote a teacher trajectory trained on the real dataset $\mathcal{D}$, where $\theta_t^*=(\theta_{I,t}^*,\theta_{T,t}^*)$ contains the parameters of both projection heads. Given a sampled starting stage $s$ and teacher interval $R$, the student is initialized from
$\hat{\theta}_s=\theta_s^*$ and trained on the synthetic set $\mathcal{S}$ for $R'$ steps to
obtain $\hat{\theta}_{s+R'}$. The synthetic dataset is optimized using the BTM objective:
\begin{equation}
\begin{aligned}
\mathcal{L}_{\mathrm{BTM}}
&=
\frac{
\|\hat{\theta}_{I,s+R'}-\theta_{I,s+R}^*\|_2^2
}{
\|\theta_{I,s}^*-\theta_{I,s+R}^*\|_2^2
}+
\frac{
\|\hat{\theta}_{T,s+R'}-\theta_{T,s+R}^*\|_2^2
}{
\|\theta_{T,s}^*-\theta_{T,s+R}^*\|_2^2
}.
\end{aligned}
\label{eq:btm}
\end{equation}

By sharing the same initialization, BTM encourages the student to reproduce the teacher's parameter updates in both branches.
Although the two projectors are trained jointly through contrastive learning, their parameter-matching errors are measured separately in the BTM objective.

\section{Method}

We first analyze why branch-wise parameter matching may fail to preserve teacher-induced image-text relation changes, highlighting the joint effects of projector errors. We then introduce MINT, which complements full-head trajectory matching by aligning the directions of teacher and student transitions in a cross-modal interaction proxy. Finally, we refine teacher targets and enrich student training signals to improve distillation under severe compression.

\subsection{Cross-Modal Effects of Projector Updates}
\label{sec:cross_modal_effects}

Image-text contrastive learning optimizes the similarities
between matched and mismatched image-text pairs.
Since these similarities are computed from the outputs
of both image and text projectors, we first examine
how the two projectors jointly determine them.
For clarity, consider a simplified linear projection model
$g_m(h_i^m;\theta_m)=W_mh_i^m$, where $m\in\{I,T\}$.
The cosine similarity between image feature $h_i^I$
and text feature $h_j^T$ is
\begin{equation}
s_{ij} =
\frac{(h_i^I)^\top W_I^\top W_T h_j^T}
{\|W_Ih_i^I\|_2\,\|W_Th_j^T\|_2}.
\label{eq:linear_similarity}
\end{equation}

To further characterize this joint interaction, we examine how image-text similarity responds to changes in the image representation:
\begin{equation}
\begin{aligned}
\frac{\partial s_{ij}}{\partial h_i^I}
&=
\frac{W_I^\top W_T h_j^T}
{\|W_Ih_i^I\|_2\,\|W_Th_j^T\|_2}-
s_{ij}\frac{W_I^\top W_Ih_i^I}
{\|W_Ih_i^I\|_2^2}.
\end{aligned}
\label{eq:similarity_gradient}
\end{equation}

The first term captures the bilinear cross-modal
interaction $W_I^\top W_T$, while the second arises
from cosine normalization. Thus, this joint interaction
directly contributes to image-text similarity and
its gradient, making it a task-relevant component
of cross-modal learning. Therefore, for MDD, preserving the cross-modal learning effects
induced by real data requires capturing how this
joint interaction evolves during training.
However, BTM measures student--teacher discrepancies
through separate parameter distances for the two
projectors. We therefore examine whether similar
branch-wise parameter errors imply similar discrepancies
in their joint interaction.
Consider a teacher and a student initialized from
the same checkpoint $\theta_s^*$. Let $W_m^*$ and
$\hat W_m$ denote their endpoint projection matrices,
respectively, and define the parameter-matching errors
as $E_m=\hat W_m-W_m^*$.
To assess how well the student reproduces the
teacher-induced cross-modal interaction changes,
we compare their changes in $W_I^\top W_T$.
Since both start from the same checkpoint, their
initial interaction terms cancel, leaving the
difference between their endpoint interactions.
Denoting this interaction discrepancy by $D_{\mathrm{int}}$
and substituting $\hat W_m=W_m^*+E_m$, we obtain
\begin{equation}
\begin{aligned}
D_{\mathrm{int}}
&=\hat W_I^\top\hat W_T-(W_I^*)^\top W_T^*\\
&=(W_I^*+E_I)^\top(W_T^*+E_T)
 -(W_I^*)^\top W_T^*\\
&=(W_I^*)^\top E_T+E_I^\top W_T^*
  +E_I^\top E_T.
\end{aligned}
\label{eq:residual_expansion}
\end{equation}

The first two terms show that each branch's parameter
error affects the joint interaction through the other
projector, while the last captures the interaction
between the two errors. Consequently, similar
branch-wise error magnitudes can yield different
cross-modal interaction discrepancies, explaining
the mismatch observed in Fig.~\ref{fig:motivation}.
Although exact parameter matching would recover
the teacher's joint interaction, nonzero errors
remain under severe compression, and BTM's separable
metric does not explicitly account for their joint
effects. This motivates complementary supervision
on joint interaction changes alongside full-head
parameter matching.  More discussion is provided in Appendix~\ref{app:parameter_function_mismatch}.

\subsection{Modality-Interaction Transition Matching}
\label{sec:mint}
\noindent\textbf{Cross-Modal Interaction Proxy.}
The preceding analysis highlights the need to explicitly supervise cross-modal interactions, rather than relying solely on branch-wise parameter matching.
We therefore define a cross-modal interaction proxy $\Psi(\theta)$ based on the bilinear interaction identified in Eq.~(5):
\begin{equation}
\Psi(\theta)=W_I(\theta_I)^\top W_T(\theta_T).
\end{equation}
This proxy captures a task-relevant component of image-text similarity through the joint action of both projectors, enabling lightweight supervision without auxiliary probe inputs.

\noindent\textbf{Matching Interaction Transitions.}
Since MDD aims to reproduce the cross-modal learning
effects induced by real-data training, we focus on
how the joint interaction changes during training,
rather than its static state.
Given a teacher start $\theta_s^*$ and target
$\theta_{s+R}^*$, we initialize the student from
$\theta_s^*$ and train it on the synthetic set
$\mathcal{S}$ for $R'$ steps to obtain
$\hat{\theta}_{s+R'}$.
The teacher and student interaction-proxy transitions
are defined from their shared start:
\begin{equation}
  \begin{aligned}
    \Delta\Psi^*
    &=\Psi(\theta_{s+R}^*)-\Psi(\theta_s^*),
    \Delta\Psi_{\mathcal{S}}=\Psi(\hat{\theta}_{s+R'})-\Psi(\theta_s^*).
  \end{aligned}
  \label{eq:proxy_transitions}
\end{equation}
Since exact transition magnitudes are difficult to
reproduce under severe compression, we align their
directions to preserve the teacher-induced pattern
of cross-modal change:
\begin{equation}
  \mathcal{L}_{\Psi}
  =
  1-
  \frac{
    \langle\Delta\Psi_{\mathcal{S}},\Delta\Psi^*\rangle_F
  }{
    \|\Delta\Psi_{\mathcal{S}}\|_F
    \|\Delta\Psi^*\|_F
  },
  \label{eq:relation_transition_loss}
\end{equation}
where $\langle\cdot,\cdot\rangle_F$ and $\|\cdot\|_F$
denote the Frobenius inner product and norm.

\paragraph{Distillation objective.}
We retain full-head parameter matching to preserve
the complete projector dynamics and complement it
with the proposed interaction-transition guidance:
\begin{equation}
  \mathcal{L}_{\mathrm{MINT}}
  =
  \mathcal{L}_{\mathrm{BTM}}
  +
  \lambda_{\Psi}\mathcal{L}_{\Psi},
  \label{eq:mint_objective}
\end{equation}
where $\lambda_{\Psi}$ controls the strength of
interaction guidance.
We optimize the synthetic set $\mathcal{S}$ by
differentiating this objective through the student
training steps.
To make this supervision more effective,
we further refine the teacher targets and enrich
the student training signals in
Sec.~\ref{sec:training_support}.

\subsection{Relation Transition Refinement}
\label{sec:training_support}

\paragraph{Stage-aligned teacher refinement.}
The interaction-transition target may vary across
teacher trajectories due to stochastic optimization.
To obtain more reliable supervision, we average
the start and target checkpoints at corresponding
stages across $K$ selected experts.
Let $\theta_t^{*,(k)}$ denote the checkpoint of
expert $k$ at stage $t$. We compute
\begin{equation}
  \bar{\theta}_t^*
  =
  \frac{1}{K}\sum_{k=1}^{K}\theta_t^{*,(k)},
  \quad t\in\{s,s+R\}.
  \label{eq:teacher_averaging}
\end{equation}
The averaged checkpoints replace the teacher
endpoints in Sec.~\ref{sec:mint}. We initialize
the student from $\bar{\theta}_s^*$ for a single
$R'$-step unroll and use the averaged endpoints
for both parameter matching and interaction-proxy
transition alignment, with the proxy evaluated
after parameter averaging. Appendix~\ref{app:teacher_refinement} provides
further analysis of this refinement.

\paragraph{Synchronous Hyperspherical Mixup (SHM).}
While teacher refinement improves the supervision
target, the limited synthetic pairs still provide
sparse angular training signals. We therefore
introduce SHM to enrich student training on the
normalized hypersphere.
At each student step, we use the normalized projector
outputs $z_i^I$ and $z_i^T$ for the $i$-th synthetic pair.
Within each mini-batch, we sample a random permutation
$\pi$ of the batch indices and a mixing coefficient
$\lambda\sim\operatorname{Beta}
(\alpha_{\mathrm{mix}},\alpha_{\mathrm{mix}})$,
where the positive shape parameter $\alpha_{\mathrm{mix}}$
controls the mixing distribution.
Both modalities share the same permutation and coefficient.
For each modality $m\in\{I,T\}$, the angle between the
embedding $z_i^m$ and its mixing partner $z_{\pi(i)}^m$ is
$\omega_i^m=\arccos((z_i^m)^\top z_{\pi(i)}^m)$.
We obtain the mixed embedding $\tilde{z}_i^m$ through
spherical interpolation:
\begin{equation}
  \tilde{z}_i^m
  =
  \frac{\sin((1-\lambda)\omega_i^m)}
       {\sin\omega_i^m}\,z_i^m
  +
  \frac{\sin(\lambda\omega_i^m)}
       {\sin\omega_i^m}\,z_{\pi(i)}^m.
  \label{eq:synchronous_slerp}
\end{equation}
For coincident embeddings, the expression is interpreted
by continuity as $\tilde{z}_i^m=z_i^m$.
Each modality follows its own spherical arc, while sharing
the mixing partner and coefficient coordinates the two
modalities.
The mixed embeddings replace the original outputs when
computing the student's weighted binary cross-entropy
contrastive loss, with the baseline similarity supervision
retained.
SHM thus enriches the angular configurations encountered
during student training without introducing an additional
distillation loss.

\begin{algorithm}[t]
\caption{Modality-Interaction Transition Matching }
    \label{alg:mint}
    \begin{algorithmic}[1]
    \footnotesize\raggedright

    \Require Teacher pool
    $\{\mathcal{T}^{*,(j)}\}_{j=1}^{N_T}$,
    synthetic budget $M$,
    teacher interval $R$,
    student steps $R'$,
    sampled teachers $K$,
    iterations $\mathit{Iter}$
    \Ensure Synthetic image--text set $\mathcal{S}$

    \State Initialize $\mathcal{S}$ with $M$ synthetic pairs
    \For{$it=1$ to $\mathit{Iter}$}

        \State Sample stage $s$ and $K$ teacher trajectories;
        obtain $\bar{\theta}_s^*$ and
        $\bar{\theta}_{s+R}^*$ via
        Eq.~\eqref{eq:teacher_averaging}

        \State Initialize student
        $\hat{\theta}_s\gets\bar{\theta}_s^*$

        \For{$r=0$ to $R'-1$}
            \State Update student using
            $\mathcal{L}_{\mathrm{wBCE}}$
            with SHM-augmented embeddings
            (Eq.~\eqref{eq:synchronous_slerp})
        \EndFor

        \State Compute $\Delta\Psi^*$ and
        $\Delta\Psi_{\mathcal{S}}$
        using Eq.~\eqref{eq:proxy_transitions}
        with averaged teacher endpoints

        \State Compute
        $\mathcal{L}_{\mathrm{MINT}}$
        using Eq.~\eqref{eq:mint_objective}

        \State Update $\mathcal{S}$
        by backpropagating through the student unroll

    \EndFor
    \State \Return $\mathcal{S}$
    \end{algorithmic}
\end{algorithm}

\section{Experiments}
\subsection{Experimental Setup}

\begin{table*}[t]
\centering
\caption{Results on Flickr-30k. We use NFNet+BERT as the distillation and evaluation networks. Full dataset performance: IR@1=21.3, IR@5=51.0, IR@10=63.6; TR@1=31.1, TR@5=61.7, TR@10=74.3. \bestkey{Best} and \secondkey{second-best} results are shaded.}
\vspace{-3mm}
\label{tab:result-main-flickr}
\begin{center}
\begin{small}
\resizebox{0.9\textwidth}{!}{%
\begin{tabular}{lc|cccc|ccccccc}
    \toprule
    \multirow{2}{*}{Pairs} & \multirow{2}{*}{Metric} & \multicolumn{4}{c|}{Coreset Selection} & \multicolumn{7}{c}{Dataset Distillation} \\
    \cmidrule(lr){3-13}
       &  & Rand & Herd & K-Cent & Forget & MTT-VL & TESLA & LoRS & CovMatch & RepBlend & APM & Ours \\
    \midrule
    \multirow{6}{*}{\shortstack{100\\(0.3\%)}}
    & IR@1  & 1.0 & 0.7 & 0.7 & 0.7 & \metric{4.7}{0.2} & \metric{0.5}{0.2} & \metric{8.3}{0.2} & \metric{10.1}{0.2} & \metric{11.5}{0.4} & \cellcolor{secondbg}\metric{12.8}{0.4} & \cellcolor{bestbg}\textbf{\metricbl{15.3}{0.1}} \\
    & IR@5  & 4.0 & 2.8 & 3.1 & 2.4 & \metric{15.7}{0.5} & \metric{2.3}{0.2} & \metric{24.1}{0.2} & \metric{28.6}{0.4} & \metric{32.0}{0.7} & \cellcolor{secondbg}\metric{34.2}{0.2} & \cellcolor{bestbg}\textbf{\metricbl{40.5}{0.8}} \\
    & IR@10 & 6.5 & 5.3 & 6.1 & 5.6 & \metric{24.6}{1.0} & \metric{4.7}{0.4} & \metric{35.1}{0.3} & \metric{40.9}{0.6} & \metric{44.5}{0.6} & \cellcolor{secondbg}\metric{47.1}{0.3} & \cellcolor{bestbg}\textbf{\metricbl{54.2}{0.6}} \\
    & TR@1  & 1.3 & 1.1 & 0.6 & 1.2 & \metric{9.9}{0.3} & \metric{5.5}{0.5} & \metric{11.8}{0.2} & \metric{14.8}{0.9} & \metric{16.2}{0.8} & \cellcolor{secondbg}\metric{17.8}{0.5} & \cellcolor{bestbg}\textbf{\metricbl{20.7}{0.6}} \\
    & TR@5  & 5.9 & 4.7 & 5.0 & 4.2 & \metric{28.3}{0.5} & \metric{19.5}{0.9} & \metric{35.8}{0.6} & \metric{38.0}{0.4} & \metric{41.7}{0.9} & \cellcolor{secondbg}\metric{43.0}{1.2} & \cellcolor{bestbg}\textbf{\metricbl{51.3}{0.8}} \\
    & TR@10 & 10.1 & 7.9 & 7.6 & 9.7 & \metric{39.1}{0.7} & \metric{28.9}{1.0} & \metric{49.2}{0.5} & \metric{50.6}{0.6} & \metric{55.5}{0.4} & \cellcolor{secondbg}\metric{57.2}{1.1} & \cellcolor{bestbg}\textbf{\metricbl{65.5}{0.5}} \\
    \midrule
    \multirow{6}{*}{\shortstack{200\\(0.7\%)}}
    & IR@1  & 1.1 & 1.5 & 1.5 & 1.2 & \metric{4.6}{0.9} & \metric{0.2}{0.1} & \metric{8.6}{0.3} & \metric{12.3}{0.4} & \metric{12.7}{0.8} & \cellcolor{secondbg}\metric{14.6}{0.1} & \cellcolor{bestbg}\textbf{\metricbl{16.2}{0.2}} \\
    & IR@5  & 4.8 & 5.5 & 5.4 & 3.1 & \metric{16.0}{1.6} & \metric{1.3}{0.2} & \metric{25.3}{0.2} & \metric{33.6}{0.3} & \metric{34.7}{0.6} & \cellcolor{secondbg}\metric{38.5}{0.2} & \cellcolor{bestbg}\textbf{\metricbl{42.2}{0.2}} \\
    & IR@10 & 9.2 & 9.3 & 9.9 & 8.4 & \metric{25.5}{2.6} & \metric{2.5}{0.2} & \metric{36.6}{0.3} & \metric{45.8}{0.2} & \metric{47.6}{0.5} & \cellcolor{secondbg}\metric{52.0}{0.3} & \cellcolor{bestbg}\textbf{\metricbl{55.0}{0.2}} \\
    & TR@1  & 2.1 & 2.3 & 2.2 & 1.5 & \metric{10.2}{0.8} & \metric{2.8}{0.5} & \metric{14.5}{0.5} & \metric{17.4}{0.5} & \metric{18.6}{0.7} & \cellcolor{secondbg}\metric{18.9}{1.2} & \cellcolor{bestbg}\textbf{\metricbl{22.9}{0.3}} \\
    & TR@5  & 8.7 & 8.4 & 8.2 & 8.4 & \metric{28.7}{1.0} & \metric{10.4}{1.5} & \metric{38.7}{0.5} & \metric{41.7}{0.5} & \metric{46.0}{0.8} & \cellcolor{secondbg}\metric{47.8}{1.4} & \cellcolor{bestbg}\textbf{\metricbl{53.2}{0.9}} \\
    & TR@10 & 13.2 & 14.4 & 13.5 & 10.2 & \metric{41.9}{1.9} & \metric{17.4}{1.6} & \metric{53.4}{0.5} & \metric{55.8}{0.5} & \metric{60.0}{0.6} & \cellcolor{secondbg}\metric{62.2}{1.1} & \cellcolor{bestbg}\textbf{\metricbl{67.4}{0.5}} \\
    \midrule
    \multirow{6}{*}{\shortstack{500\\(1.7\%)}}
    & IR@1  & 2.4 & 3.0 & 3.5 & 1.8 & \metric{6.6}{0.3} & \metric{1.1}{0.2} & \metric{10.0}{0.2} & \metric{14.7}{0.3} & \metric{17.0}{0.6} & \cellcolor{secondbg}\metric{17.5}{0.3} & \cellcolor{bestbg}\textbf{\metricbl{18.1}{0.2}} \\
    & IR@5  & 10.5 & 10.0 & 10.4 & 9.0 & \metric{20.2}{1.2} & \metric{7.3}{0.4} & \metric{28.9}{0.7} & \metric{38.4}{0.4} & \metric{42.5}{0.5} & \cellcolor{secondbg}\metric{43.5}{0.2} & \cellcolor{bestbg}\textbf{\metricbl{44.8}{0.5}} \\
    & IR@10 & 17.4 & 17.0 & 17.3 & 15.9 & \metric{30.0}{2.1} & \metric{12.6}{0.5} & \metric{41.6}{0.6} & \metric{51.4}{0.3} & \metric{55.9}{0.6} & \cellcolor{secondbg}\metric{56.8}{0.3} & \cellcolor{bestbg}\textbf{\metricbl{58.0}{0.3}} \\
    & TR@1  & 5.2 & 5.1 & 4.9 & 3.6 & \metric{13.3}{0.6} & \metric{5.1}{0.2} & \metric{15.5}{0.5} & \metric{19.9}{0.6} & \cellcolor{secondbg}\metric{22.5}{0.4} & \metric{21.6}{0.4} & \cellcolor{bestbg}\textbf{\metricbl{26.9}{0.9}} \\
    & TR@5  & 18.3 & 16.4 & 16.4 & 12.3 & \metric{32.8}{1.8} & \metric{15.3}{0.5} & \metric{39.8}{0.6} & \metric{46.7}{0.9} & \cellcolor{secondbg}\metric{53.2}{0.3} & \metric{52.7}{0.2} & \cellcolor{bestbg}\textbf{\metricbl{57.0}{1.2}} \\
    & TR@10 & 25.7 & 24.3 & 23.3 & 19.3 & \metric{46.8}{0.8} & \metric{23.8}{0.3} & \metric{53.7}{0.3} & \metric{59.5}{0.7} & \cellcolor{secondbg}\metric{66.7}{0.3} & \metric{66.4}{0.4} & \cellcolor{bestbg}\textbf{\metricbl{70.9}{0.8}} \\
    \bottomrule
\end{tabular}%
}
\end{small}
\end{center}
\vspace{-2mm}
\end{table*}

\begin{table*}[t]
\centering
\caption{Results on MS-COCO. Both distillation and validation are performed using NFNet+BERT. The model trained on full dataset performs: IR@1=14.6, IR@5=38.9, IR@10=53.2; TR@1=20.6, TR@5=46.8, TR@10=61.3. For fairness, both LoRS and ours synthesize one fewer pair under each distillation budget (e.g., 99 pairs for a budget of 100). \bestkey{Best} and \secondkey{second-best} results are shaded.}
\vspace{-3mm}
\label{tab:result-main-coco}
\begin{center}
\begin{small}
\resizebox{0.9\textwidth}{!}{%
\begin{tabular}{lc|cccc|ccccccc}
    \toprule
    \multirow{2}{*}{Pairs} & \multirow{2}{*}{Metric} & \multicolumn{4}{c|}{Coreset Selection} & \multicolumn{7}{c}{Dataset Distillation} \\
    \cmidrule(lr){3-13}
    &  & Rand & Herd & K-Cent & Forget & MTT-VL & TESLA & LoRS & CovMatch & RepBlend & APM & Ours \\
    \midrule
    \multirow{6}{*}{\shortstack{100\\(0.8\textperthousand)}}
    & IR@1  & 0.3 & 0.5 & 0.4 & 0.3 & \metric{1.3}{0.1} & \metric{0.3}{0.2} & \metric{1.8}{0.1} & \metric{2.8}{0.1} & \metric{4.1}{0.3} & \cellcolor{secondbg}\metric{4.7}{0.2} & \cellcolor{bestbg}\textbf{\metricbl{6.7}{0.1}} \\
    & IR@5  & 1.3 & 1.4 & 1.4 & 1.5 & \metric{5.4}{0.3} & \metric{1.0}{0.4} & \metric{7.1}{0.2} & \metric{10.5}{0.2} & \metric{13.9}{0.8} & \cellcolor{secondbg}\metric{16.2}{0.2} & \cellcolor{bestbg}\textbf{\metricbl{21.2}{0.3}} \\
    & IR@10 & 2.7 & 3.5 & 2.5 & 2.5 & \metric{9.5}{0.5} & \metric{1.8}{0.5} & \metric{12.2}{0.2} & \metric{17.7}{0.3} & \metric{22.3}{0.5} & \cellcolor{secondbg}\metric{25.8}{0.3} & \cellcolor{bestbg}\textbf{\metricbl{32.2}{0.3}} \\
    & TR@1  & 0.8 & 0.8 & 1.4 & 0.7 & \metric{2.5}{0.3} & \metric{2.0}{0.2} & \metric{3.3}{0.2} & \metric{3.8}{0.1} & \metric{5.2}{0.5} & \cellcolor{secondbg}\metric{6.2}{0.4} & \cellcolor{bestbg}\textbf{\metricbl{7.8}{0.3}} \\
    & TR@5  & 3.0 & 2.1 & 3.7 & 2.6 & \metric{10.0}{0.5} & \metric{7.7}{0.5} & \metric{12.2}{0.3} & \metric{13.1}{0.3} & \metric{17.9}{0.9} & \cellcolor{secondbg}\metric{20.0}{0.5} & \cellcolor{bestbg}\textbf{\metricbl{24.6}{0.4}} \\
    & TR@10 & 5.0 & 4.9 & 5.5 & 4.8 & \metric{15.7}{0.4} & \metric{13.5}{0.3} & \metric{19.6}{0.3} & \metric{21.1}{0.2} & \metric{28.0}{0.3} & \cellcolor{secondbg}\metric{31.1}{0.5} & \cellcolor{bestbg}\textbf{\metricbl{36.2}{0.3}} \\
    \midrule
    \multirow{6}{*}{\shortstack{200\\(1.7\textperthousand)}}
    & IR@1  & 0.6 & 0.9 & 0.7 & 0.6 & \metric{1.7}{0.1} & \metric{0.1}{0.1} & \metric{2.4}{0.1} & \metric{3.8}{0.1} & \cellcolor{secondbg}\metric{6.1}{0.8} & \cellcolor{secondbg}\metric{6.1}{0.2} & \cellcolor{bestbg}\textbf{\metricbl{8.4}{0.2}} \\
    & IR@5  & 2.3 & 2.4 & 2.1 & 2.8 & \metric{6.5}{0.4} & \metric{0.2}{0.1} & \metric{9.3}{0.2} & \metric{13.4}{0.1} & \metric{19.3}{0.7} & \cellcolor{secondbg}\metric{19.6}{0.2} & \cellcolor{bestbg}\textbf{\metricbl{25.1}{0.4}} \\
    & IR@10 & 4.4 & 4.1 & 5.8 & 4.9 & \metric{12.3}{0.8} & \metric{0.5}{0.1} & \metric{15.5}{0.2} & \metric{21.8}{0.2} & \metric{29.8}{0.5} & \cellcolor{secondbg}\metric{30.4}{0.3} & \cellcolor{bestbg}\textbf{\metricbl{37.2}{0.6}} \\
    & TR@1  & 1.0 & 1.0 & 1.2 & 1.1 & \metric{3.3}{0.2} & \metric{0.7}{0.2} & \metric{4.3}{0.1} & \metric{5.3}{0.2} & \metric{6.9}{0.6} & \cellcolor{secondbg}\metric{7.7}{0.5} & \cellcolor{bestbg}\textbf{\metricbl{10.3}{0.2}} \\
    & TR@5  & 4.0 & 3.6 & 3.8 & 3.5 & \metric{11.9}{0.6} & \metric{3.1}{0.5} & \metric{14.2}{0.3} & \metric{17.3}{0.2} & \metric{21.8}{0.9} & \cellcolor{secondbg}\metric{23.6}{0.7} & \cellcolor{bestbg}\textbf{\metricbl{29.3}{0.6}} \\
    & TR@10 & 7.2 & 7.7 & 7.5 & 7.0 & \metric{19.4}{1.2} & \metric{5.3}{0.8} & \metric{22.6}{0.2} & \metric{27.0}{0.2} & \metric{32.3}{0.7} & \cellcolor{secondbg}\metric{35.3}{0.9} & \cellcolor{bestbg}\textbf{\metricbl{42.1}{1.0}} \\
    \midrule
    \multirow{6}{*}{\shortstack{500\\(4.4\textperthousand)}}
    & IR@1  & 1.1 & 1.7 & 1.1 & 0.8 & \metric{2.5}{0.5} & \metric{0.8}{0.2} & \metric{2.8}{0.2} & \metric{5.4}{0.1} & \metric{6.2}{0.1} & \cellcolor{secondbg}\metric{7.1}{0.2} & \cellcolor{bestbg}\textbf{\metricbl{8.6}{0.3}} \\
    & IR@5  & 5.0 & 5.3 & 6.3 & 5.8 & \metric{8.9}{0.7} & \metric{3.6}{0.6} & \metric{9.9}{0.5} & \metric{18.0}{0.1} & \metric{19.9}{0.3} & \cellcolor{secondbg}\metric{21.8}{0.3} & \cellcolor{bestbg}\textbf{\metricbl{25.6}{0.6}} \\
    & IR@10 & 8.7 & 9.9 & 10.5 & 8.2 & \metric{15.8}{1.5} & \metric{6.7}{0.9} & \metric{16.5}{0.7} & \metric{28.2}{0.1} & \metric{30.6}{0.1} & \cellcolor{secondbg}\metric{33.3}{0.4} & \cellcolor{bestbg}\textbf{\metricbl{37.8}{0.4}} \\
    & TR@1  & 1.9 & 1.9 & 2.5 & 2.1 & \metric{5.0}{0.4} & \metric{1.7}{0.4} & \metric{5.3}{0.3} & \cellcolor{secondbg}\metric{8.1}{0.3} & \metric{7.0}{0.2} & \metric{8.0}{0.4} & \cellcolor{bestbg}\textbf{\metricbl{10.7}{0.6}} \\
    & TR@5  & 7.5 & 7.8 & 8.7 & 8.2 & \metric{17.2}{1.3} & \metric{5.9}{0.8} & \metric{18.3}{1.5} & \metric{23.5}{0.3} & \metric{22.0}{0.3} & \cellcolor{secondbg}\metric{24.3}{0.3} & \cellcolor{bestbg}\textbf{\metricbl{30.4}{0.5}} \\
    & TR@10 & 12.5 & 13.7 & 14.3 & 13.0 & \metric{26.0}{1.9} & \metric{10.2}{1.0} & \metric{27.9}{1.4} & \metric{34.6}{0.6} & \metric{32.9}{0.6} & \cellcolor{secondbg}\metric{37.1}{0.4} & \cellcolor{bestbg}\textbf{\metricbl{43.2}{0.8}} \\
    \bottomrule
\end{tabular}%
}
\end{small}
\end{center}
\vspace{-2mm}
\end{table*}

\begin{table}[t]
\centering
\caption{Cross-architecture generalization on Flickr-30K with 500 pairs, distilled using NFNet+BERT. LoRS and ours use 499 pairs. IR and TR average R@1, R@5, and R@10, and Mean averages IR and TR. \bestkey{Best} and \secondkey{second-best} displayed results are shaded.}
\label{tab:cross-arch}
\begin{small}
\begin{sc}
\resizebox{1\linewidth}{!}{%
    \begin{tabular}{ll|ccc}
    \toprule
    {Evaluation} & {Method} & IR & TR & Mean \\
    \midrule
    \multirow{5}{*}{\shortstack{ResNet\\+BERT}}
    & TESLA~\citep{cui2023scaling} & \metric{10.3}{0.3} & \metric{17.5}{0.6} & \metric{13.9}{0.3} \\
    & LoRS~\citep{xu2024lors} & \metric{12.1}{0.1} & \metric{19.2}{0.4} & \metric{15.7}{0.2} \\
    & RepBlend~\citep{zhang2025modalitycollapserepresentationsblending_arxiv2025} & \metric{14.0}{0.2} & \metric{22.2}{0.5} & \metric{18.1}{0.3} \\
    & APM~\citep{bo2026efficient} & \cellcolor{secondbg}\metric{19.8}{0.2} & \cellcolor{secondbg}\metric{23.0}{0.5} & \cellcolor{secondbg}\metric{21.4}{0.3} \\
    & Ours & \cellcolor{bestbg}\textbf{\metricbl{20.0}{0.2}} & \cellcolor{bestbg}\textbf{\metricbl{27.1}{0.0}} & \cellcolor{bestbg}\textbf{\metricbl{23.5}{0.1}} \\
    \midrule
    \multirow{5}{*}{\shortstack{RegNet\\+BERT}}
    & TESLA~\citep{cui2023scaling} & \metric{10.6}{0.8} & \metric{17.5}{0.4} & \metric{14.1}{0.4} \\
    & LoRS~\citep{xu2024lors} & \metric{12.4}{0.2} & \metric{19.3}{0.2} & \metric{15.8}{0.1} \\
    & RepBlend~\citep{zhang2025modalitycollapserepresentationsblending_arxiv2025} & \metric{13.9}{0.2} & \cellcolor{bestbg}\textbf{\metricbl{22.8}{0.4}} & \cellcolor{secondbg}\metric{18.4}{0.2} \\
    & APM~\citep{bo2026efficient} & \cellcolor{secondbg}\metric{15.8}{0.2} & \metric{20.7}{0.3} & \metric{18.3}{0.2} \\
    & Ours & \cellcolor{bestbg}\textbf{\metricbl{16.0}{0.1}} & \cellcolor{secondbg}\metric{22.7}{0.2} & \cellcolor{bestbg}\textbf{\metricbl{19.4}{0.1}} \\
    \bottomrule
    \end{tabular}%
}
\end{sc}
\end{small}
\end{table}

\begin{table}[t]
\centering
\caption{Component ablation on MS-COCO with 100 synthetic pairs. $\mathcal{L}_{\Psi}$ denotes interaction-transition guidance, SHM denotes Synchronous Hyperspherical Mixup, and Teacher Ref. denotes stage-aligned teacher refinement. IR and TR average R@1, R@5, and R@10, while Mean averages IR and TR. The best results are shaded.}
\label{tab:ablation_loss}
\small
\setlength{\tabcolsep}{4pt}
\renewcommand{\arraystretch}{1.15}
\newcommand{\ablationyes}{\textcolor{mainblue}{$\checkmark$}}
\newcommand{\ablationno}{\textcolor{lightblue!35}{$\times$}}
\resizebox{0.85\columnwidth}{!}{%
\begin{tabular}{ccc|ccc}
    \toprule
    $\mathcal{L}_{\Psi}$ & SHM & Teacher Ref. & IR & TR & Mean \\
    \midrule
    \ablationno  & \ablationno  & \ablationno  & \metric{12.7}{0.3} & \metric{16.1}{0.1} & \metric{14.4}{0.1} \\
    \ablationyes & \ablationno  & \ablationno  & \metric{16.4}{0.4} & \metric{16.8}{0.4} & \metric{16.6}{0.4} \\
    \ablationyes & \ablationyes & \ablationno  & \metric{17.4}{0.4} & \metric{19.6}{0.2} & \metric{18.5}{0.2} \\
    \ablationyes & \ablationno  & \ablationyes & \metric{18.0}{0.0} & \metric{20.9}{0.0} & \metric{19.4}{0.0} \\
    \ablationno  & \ablationyes & \ablationyes & \metric{18.3}{0.5} & \metric{20.4}{0.5} & \metric{19.4}{0.5} \\
    \rowcolor{bestbg}
    \ablationyes & \ablationyes & \ablationyes & \textbf{\metricbl{20.0}{0.2}} & \textbf{\metricbl{22.9}{0.2}} & \textbf{\metricbl{21.5}{0.2}} \\
    \bottomrule
\end{tabular}%
}
\end{table}

\noindent\textbf{Datasets and Evaluation.}
Following prior MDD studies~\citep{xu2024lors,zhang2025modalitycollapserepresentationsblending_arxiv2025}, we conduct experiments on Flickr30K~\citep{Flickr} and MS-COCO~\citep{COCO}. Flickr30K contains approximately 31K images, while MS-COCO contains about 123K images, each paired with five captions.
We adopt the Karpathy split~\citep{karpathy2015deep}, following previous works.
Performance is evaluated on bidirectional image-text retrieval using Recall@$K$ ($K\in\{1,5,10\}$).
IR@$K$ denotes text-to-image retrieval, while TR@$K$ denotes image-to-text retrieval. All experiments are conducted on a single NVIDIA RTX 3090 GPU, and every reported number is averaged over 3 independent
runs with different random seeds.

\noindent\textbf{Network Architectures.}
Following RepBlend~\citep{zhang2025modalitycollapserepresentationsblending_arxiv2025}, we use an ImageNet-pretrained NFNet~\citep{brock2021high} as the image encoder and a pretrained BERT-base~\citep{devlin2018bert} as the text encoder. The two encoders are frozen, while their modality-specific projection heads are optimized to map image and text features into a shared embedding space. Unless otherwise specified, the same NFNet+BERT architecture is used for both dataset distillation and evaluation.
We further validate MINT using DINOv2~\citep{oquab2024dinov2} as the image encoder and BGE~\citep{xiao2024c} as the text encoder, with results reported in Appendix~\ref{supp:other_architecture}.

\noindent\textbf{Baselines.}
Following the experimental protocol of RepBlend~\citep{zhang2025modalitycollapserepresentationsblending_arxiv2025}, we compare our method with both coreset selection and multimodal dataset distillation approaches. The coreset baselines include Random sampling, Herding~\citep{c-herd}, K-Center~\citep{c-kcenter}, and Forgetting~\citep{c-forget}. For dataset distillation, we compare against MTT-VL~\citep{wu2024visionlanguage}, TESLA~\citep{cui2023scaling}, LoRS~\citep{xu2024lors}, CovMatch~\citep{lee2026covmatch}, RepBlend~\citep{zhang2025modalitycollapserepresentationsblending_arxiv2025}, and APM~\citep{bo2026efficient}. All methods are evaluated under the same NFNet+BERT setting and distillation budgets for a fair comparison.

\subsection{Main Results}
\noindent\textbf{Flickr30K and MS-COCO.}
Tables~\ref{tab:result-main-flickr} and~\ref{tab:result-main-coco} present the retrieval results on Flickr30K and MS-COCO, respectively.
On Flickr30K, MINT achieves 54.2\% IR@10 and 65.5\% TR@10 with only 100 synthetic pairs, outperforming the strongest baseline, APM, by 7.1 and 8.3 percentage points, respectively.
This advantage persists across all evaluated budgets, with MINT achieving the best results across all six retrieval metrics.
On MS-COCO, MINT similarly outperforms all competing methods across retrieval metrics and distillation budgets.
With only 100 synthetic pairs, it improves IR@10 and TR@10 over APM by 6.4 and 5.1 percentage points, respectively.
These improvements remain consistent as the distillation budget increases.
Overall, the results demonstrate the effectiveness of MINT across datasets and its particular advantage under severe data compression.
Overall, these results further demonstrate that preserving cross-modal relation transitions complements conventional parameter matching, allowing distilled data to better retain the training utility of real data and improve downstream retrieval performance.

\noindent\textbf{Cross-Architecture Generalization.}
Following prior studies~\citep{xu2024lors,zhang2025modalitycollapserepresentationsblending_arxiv2025,bo2026efficient},
we distill synthetic pairs using NFNet+BERT and evaluate them with
ResNet+BERT and RegNet+BERT on Flickr30K under the 500-pair setting.
As shown in Table~\ref{tab:cross-arch}, MINT achieves the best IR and overall Mean scores on both architectures, reaching 20.0 and 23.5 with ResNet+BERT and 16.0 and 19.4 with RegNet+BERT, respectively.
These results demonstrate the transferability of distilled image-text pairs across different image encoders.

\subsection{Ablation Study}
\noindent\textbf{Component Analyses.}
To assess the contribution of each component, we conduct an ablation study on MS-COCO under the challenging 100-pair setting. We evaluate different combinations of the interaction-transition loss $\mathcal{L}_{\Psi}$, Synchronous Hyperspherical Mixup (SHM), and stage-aligned teacher refinement, as reported in Table~\ref{tab:ablation_loss}.
Adding $\mathcal{L}_{\Psi}$ alone improves Mean Recall from 14.4 to 16.6, demonstrating the effectiveness of relation-transition guidance beyond conventional parameter matching. Both SHM and teacher refinement provide further gains. Combining all three components achieves the best performance across all metrics. Notably, removing $\mathcal{L}_{\Psi}$ from the full model reduces Mean Recall from 21.5 to 19.4, confirming its additional contribution beyond the auxiliary components. These results demonstrate the complementary benefits of relation-transition guidance, SHM, and teacher refinement for downstream retrieval.

\begin{figure}[t]
    \centering
    \includegraphics[width=1\linewidth]{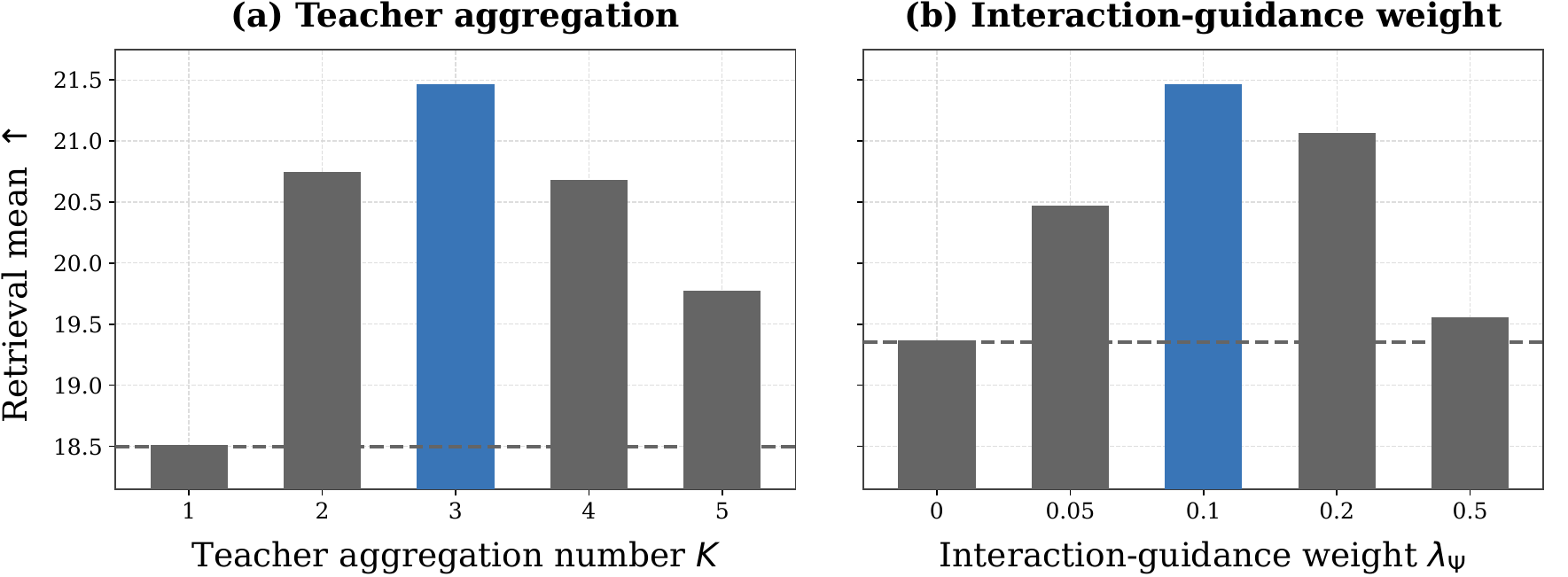}
    \caption{Sensitivity to (a) the teacher aggregation number $K$ and (b) the interaction-guidance weight $\lambda_{\Psi}$ on MS-COCO with 100 synthetic pairs. Performance is measured by Mean Recall, averaged over image and text retrieval. Dashed lines indicate the corresponding reference configurations. }
    \label{fig:ablation_k_psi}
\end{figure}

\noindent\textbf{Hyperparameters.}
We further investigate the effects of the teacher aggregation number $K$ and the relation-transition loss weight $\lambda_{\Psi}$.
Here, $K{=}1$ disables stage-aligned teacher refinement, while $\lambda_{\Psi}{=}0$ removes relation-transition guidance.
As shown in Figure~\ref{fig:ablation_k_psi}(a), aggregating multiple teacher trajectories consistently improves performance over $K{=}1$ across the evaluated settings, with the best result at $K{=}3$.
Similarly, Figure~\ref{fig:ablation_k_psi}(b) shows that relation-transition guidance consistently improves performance across different nonzero weights, achieving the best result at $\lambda_{\Psi}{=}0.1$.
These results demonstrate the robustness of both components to hyperparameter choices.
We therefore use $K{=}3$ and $\lambda_{\Psi}{=}0.1$ by default unless otherwise specified.

\subsection{Parameter--Relation Mismatch Analysis}

We investigate whether MINT better preserves the cross-modal relations induced by real-data training and examine the contribution of relation-transition guidance to this improvement.

\begin{figure}[t]
    \centering
    \includegraphics[width=1\linewidth]{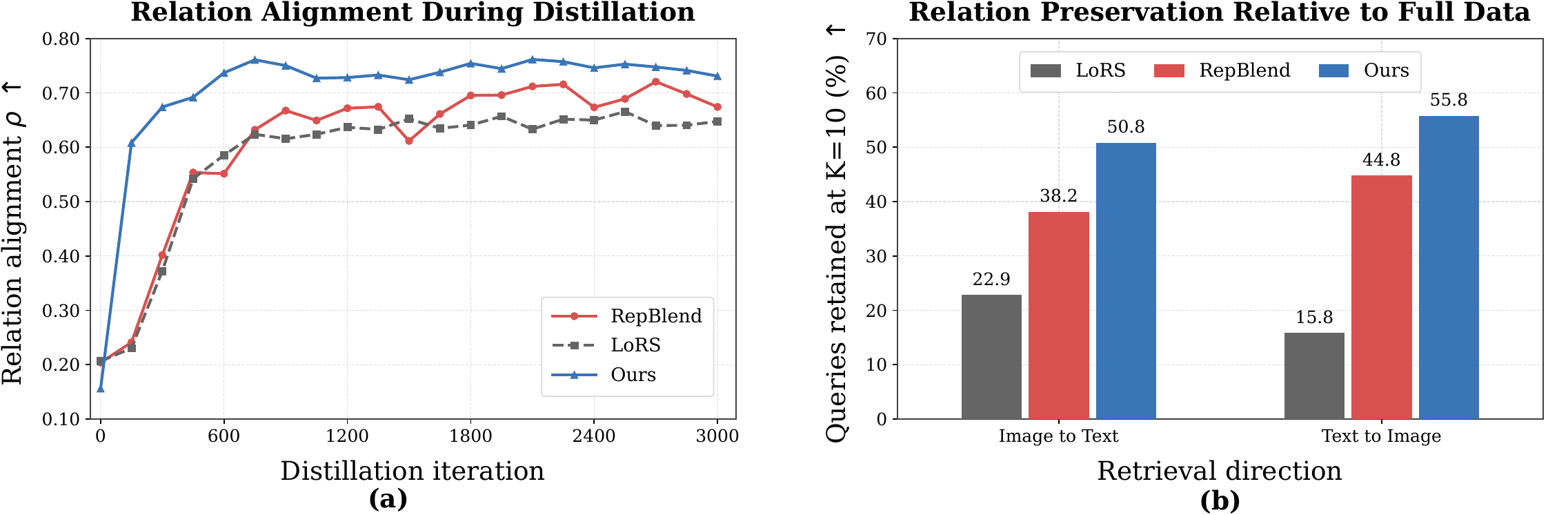}

\caption{Relation alignment during distillation and downstream retrieval retention on MS-COCO with 100 pairs.  (a) Mean alignment between teacher- and student-induced image-text similarity changes during distillation, measured using complete projection heads. (b) Fraction of the full-data model's correct R@10 queries retained after training on distilled pairs.}
    \label{fig:Relation_Preservation}
\end{figure}

\noindent\textbf{Relation Alignment During Distillation.}
We first examine how well student updates reproduce teacher-induced changes in image-text similarities. We measure relation alignment $\rho$ using the complete, normalized projection heads on fixed evaluation pairs (Appendix~\ref{app:mismatch_analysis}).
As shown in Figure~\ref{fig:Relation_Preservation}(a), MINT consistently achieves higher alignment than LoRS and RepBlend throughout distillation.
These results indicate that MINT more faithfully reproduces the cross-modal relation changes induced by real-data training.

\noindent\textbf{Retrieval Retention After Training.}
We next examine whether improved relation alignment leads to better preservation of downstream retrieval behavior.
Unlike standard recall, we measure the fraction of queries correctly retrieved by the full-data model at R@10 that remain correct after training on distilled data.
This better reflects the goal of dataset distillation: preserving the training utility of real data with a compact synthetic set.
As shown in Figure~\ref{fig:Relation_Preservation}(b), MINT retains 50.8\% and 55.8\% of these queries for TR and IR, respectively, outperforming RepBlend in both directions.
These results suggest that MINT better preserves both teacher-induced relation changes and the retrieval behavior learned from real data.

\begin{table}[t]
\centering
\caption{Effect of relation-transition guidance on final relation preservation and retrieval on MS-COCO with 100 pairs. $\mathcal{L}_{\mathrm{BTM}}$ and $\mathcal{L}_{\Psi}$ denote parameter-matching and proxy-transition losses, respectively. Final $\rho_{\mathrm{final}}$ measures cross-modal relation alignment between full-data and distilled-data models using complete projection heads. Mean averages IR and TR. Best results are bold, and Full MINT is shaded.}
\label{tab:mismatch_diagnostics}
\small
\setlength{\tabcolsep}{4pt}
\renewcommand{\arraystretch}{1.15}
\resizebox{0.9\columnwidth}{!}{%
\begin{tabular}{l|cccc}
    \toprule
    Method
    & $\mathcal{L}_{\mathrm{BTM}}\downarrow$
    & $\mathcal{L}_{\Psi}\downarrow$
    & Final $\rho_{\mathrm{final}}\uparrow$
    & Mean (\%) $\uparrow$ \\
    \midrule
    BTM
    & \metricblbold{1.36} & 0.26 & 0.71 & 14.37 \\
    BTM $+$ $\mathcal{L}_{\Psi}$
    & 1.37 & 0.23 & 0.80 & 16.61 \\
    MINT w/o $\mathcal{L}_{\Psi}$
    & 1.42 & 0.20 & 0.81 & 19.36 \\
    \rowcolor{bestbg}
    Full MINT
    & 1.42 & \metricblbold{0.17}
    & \metricblbold{0.84}
    & \metricblbold{21.46} \\
    \bottomrule
\end{tabular}%
}
\end{table}

\noindent\textbf{Effect of Interaction-Transition Guidance.}
Figure~\ref{fig:Relation_Preservation}(a) shows that MINT better aligns teacher- and student-induced relation changes during distillation.
Since $\mathcal{L}_{\Psi}$ measures the directional discrepancy between interaction-proxy transitions, we further examine whether this guidance improves final cross-modal relation preservation.
Specifically, we measure final relation alignment $\rho_{\mathrm{final}}$ between models trained on distilled and full data using cosine similarities from their complete projection heads.
As shown in Table~\ref{tab:mismatch_diagnostics}, adding $\mathcal{L}_{\Psi}$ reduces the interaction-transition loss and improves final relation alignment and Mean Recall, while leaving the parameter-matching loss nearly unchanged, both with vanilla BTM and with the auxiliary components enabled.
These results demonstrate that interaction-transition guidance complements parameter matching, benefiting both cross-modal relation preservation and downstream retrieval.

\begin{table}[t]
\centering
\caption{Retrieval performance and computational efficiency
on Flickr30K with 100 distilled pairs, using NFNet+BERT
for both distillation and evaluation.}
\label{tab:efficiency_comparison_main}

\footnotesize
\setlength{\tabcolsep}{4pt}
\renewcommand{\arraystretch}{1.12}
\resizebox{0.9\columnwidth}{!}{%
\begin{tabular*}{\linewidth}{@{\extracolsep{\fill}}lccc@{}}
\toprule
\textbf{Methods} & \textbf{LoRS} & \textbf{RepBlend} & \textbf{Ours} \\
\midrule
\textbf{IR@1 / TR@1} (\%)
& 8.3 / 11.8
& 11.5 / 16.2
& \textbf{15.3 / 20.7} \\
\midrule

\multicolumn{4}{c}{\cellcolor{bestbg}{\textbf{Buffer}}}\\
\midrule
\textbf{Speed (min/traj) $\downarrow$}
& 70.0
& \textbf{40.0}
& \textbf{40.0} \\
\textbf{Memory (GB/traj) $\downarrow$}
& 1.6
& \textbf{0.7}
& \textbf{0.7} \\
\midrule

\multicolumn{4}{c}{\cellcolor{bestbg}{\textbf{Distillation}}} \\
\midrule
\textbf{Speed (s/iter) $\downarrow$}
& 11.5
& \textbf{1.7}
& 2.1 \\
\textbf{Peak GPU VRAM (GB) $\downarrow$}
& 21.8
& \textbf{10.2}
& \textbf{10.2} \\
\bottomrule
\end{tabular*}}
\end{table}

\subsection{Efficiency Comparison}
We evaluate the computational efficiency of our complete method against LoRS
and RepBlend on Flickr30K under the 100-pair setting. Our method fully follows the setting of RepBlend. Therefore, both methods have the
same buffer time and storage cost.
As shown in Table~\ref{tab:efficiency_comparison_main}, our full method increases
the distillation time only from 1.7 to 2.1 seconds per iteration compared with
RepBlend, while retaining the same 10.2 GB peak GPU memory. Under this
comparable computational cost, it improves IR@1 from 11.5 to 15.3 and TR@1
from 16.2 to 20.7. These results show that the retrieval gains are achieved
without relying on substantially greater computation or memory.

\section{Conclusion}
In this work, we investigate multimodal dataset distillation from the perspective of cross-modal relation preservation.
We identify a parameter--relation mismatch: similar parameter-matching errors can induce markedly different image-text relation changes due to the joint effects of the two projectors.
To address this mismatch, we propose Modality-Interaction Transition Matching (MINT), which complements full-head parameter matching with directional alignment of cross-modal interaction proxy transitions.
We further employ stage-aligned teacher refinement to improve target reliability and Synchronous Hyperspherical Mixup to enrich student training signals.
Experiments on Flickr30K and MS-COCO demonstrate improved relation alignment and downstream retrieval performance, highlighting the benefit of explicitly guiding modality-interaction transitions during multimodal dataset distillation.

\section{LLM Usage Statement}
\label{sec:llm_statement}
Claude (Anthropic) and Codex (OpenAI) were used solely for
language polishing and table/\LaTeX{} formatting.
The authors developed the methodology, conducted the experiments,
verified all scientific claims, and take full responsibility
for the paper's accuracy, originality, and integrity.

{
    \small
    \bibliographystyle{ieeenat_fullname}
    \bibliography{main}
}

\clearpage
\appendix
\setcounter{page}{1}
\maketitlesupplementary
\setcounter{secnumdepth}{2}

\section{More Related Works}
\label{app:related_work}
\noindent\textbf{Unimodal Dataset Distillation.}
Dataset distillation (DD) condenses a large dataset into a compact synthetic set that preserves its training utility~\citep{wang2018dataset_arxiv2018}. Existing methods optimize synthetic data through gradient matching~\citep{dc2021,dsa2021,lee2022dataset,shin2023loss}, trajectory matching~\citep{cazenavette2022dataset_cvpr2022,cui2023scaling,FTD,seqmatch}, or distribution and feature-statistics matching~\citep{wang2022cafe_cvpr2022,DM,sajedi2023datadam_iccv2023,sun2024diversity_cvpr2024,deng2024iid}. Recent approaches improve scalability through decoupled synthesis~\citep{yin2024squeeze_nips2024,shao2024generalized_cvpr2024}, soft-label supervision~\citep{qin2024label_arxiv2024}, and generative priors~\citep{gu2024efficient_cvpr2024,su2024d_cvpr2024,zou2025_iccv2025,chen2025igd_iclr2025}. Beyond image classification, DD has been extended to text~\citep{lu2025unidetox_iclr2025,maekawa2024dilm_naacl2024}, video~\citep{ding2025condensing,wang2024dancing_cvpr2024}, and graphs~\citep{liu2023graph,zhang2024navigating}, whereas multimodal distillation must additionally preserve cross-modal correspondences and joint learning effects.

\noindent\textbf{Multimodal Dataset Distillation.}
MTT-VL~\citep{wu2024visionlanguage} introduced multimodal
dataset distillation (MDD) by extending trajectory matching
to paired image--text data.
Within the trajectory-matching paradigm,
RepBlend~\citep{zhang2025modalitycollapserepresentationsblending_arxiv2025}
mitigates modality collapse through representation blending
and symmetric projector matching.
Other methods refine teacher dynamics through
phase-specific~\citep{guo2026multimodal} or asynchronous
trajectories~\citep{qiasynchronous}, while
APM~\citep{bo2026efficient} improves efficiency through
analytic parameter matching.
Generative~\citep{zhao2025efficient} and learning-free
synthesis~\citep{choi2026multimodal} provide alternative
approaches.
Several MDD methods improve cross-modal relation
preservation through explicit similarity or feature-level
supervision. LoRS~\citep{xu2024lors} enriches image--text
correspondence supervision with a learnable low-rank similarity
matrix, while CovMatch~\citep{lee2026covmatch} aligns
cross-modal feature covariance.
MDM~\citep{jeong2026multimodal} matches joint feature
distributions on the hypersphere, and correspondence-coverage
matching~\citep{dang2026correspondence} further emphasizes
cross-modal correspondences.
In summary, these relation-oriented methods supervise
cross-modal relations on the data or feature side, whereas
trajectory-based methods measure student--teacher
discrepancies separately for each modality branch in
parameter space.
Neither line of work explicitly constrains
how the updates of the two projectors jointly reshape
image--text relations.
To the best of our knowledge, MINT is the first MDD method
to construct relation supervision directly from the joint
parameter interaction of the two projectors.

\noindent\textbf{Cross-Modal Interactions in Contrastive Learning.}
CLIP~\citep{radford2021learning_icml2021} learns
cross-modal representations through contrastive
optimization of modality-specific projectors.
Prior studies have shown that contrastive learning
shapes the geometry of image--text representations,
including the modality gap~\citep{liang2022mind}.
Semantic similarities across vision and language
encoders~\citep{maniparambil2024vision} and shared
orthogonal mappings between independently trained
multimodal spaces~\citep{gupta2026canonicalizing}
further reveal structural relationships between
modalities.
Projector-induced operators have also been studied
for intra-modal alignment~\citep{magistri2026isoclip}.
These studies highlight the importance of representation
geometry and projector structure in multimodal learning.
Motivated by the joint role of image and text projectors,
MINT further investigates how their updates affect
cross-modal relations, using interaction transitions
to guide multimodal dataset distillation.

\begin{figure}[t]
    \centering
    \includegraphics[width=0.8\linewidth]{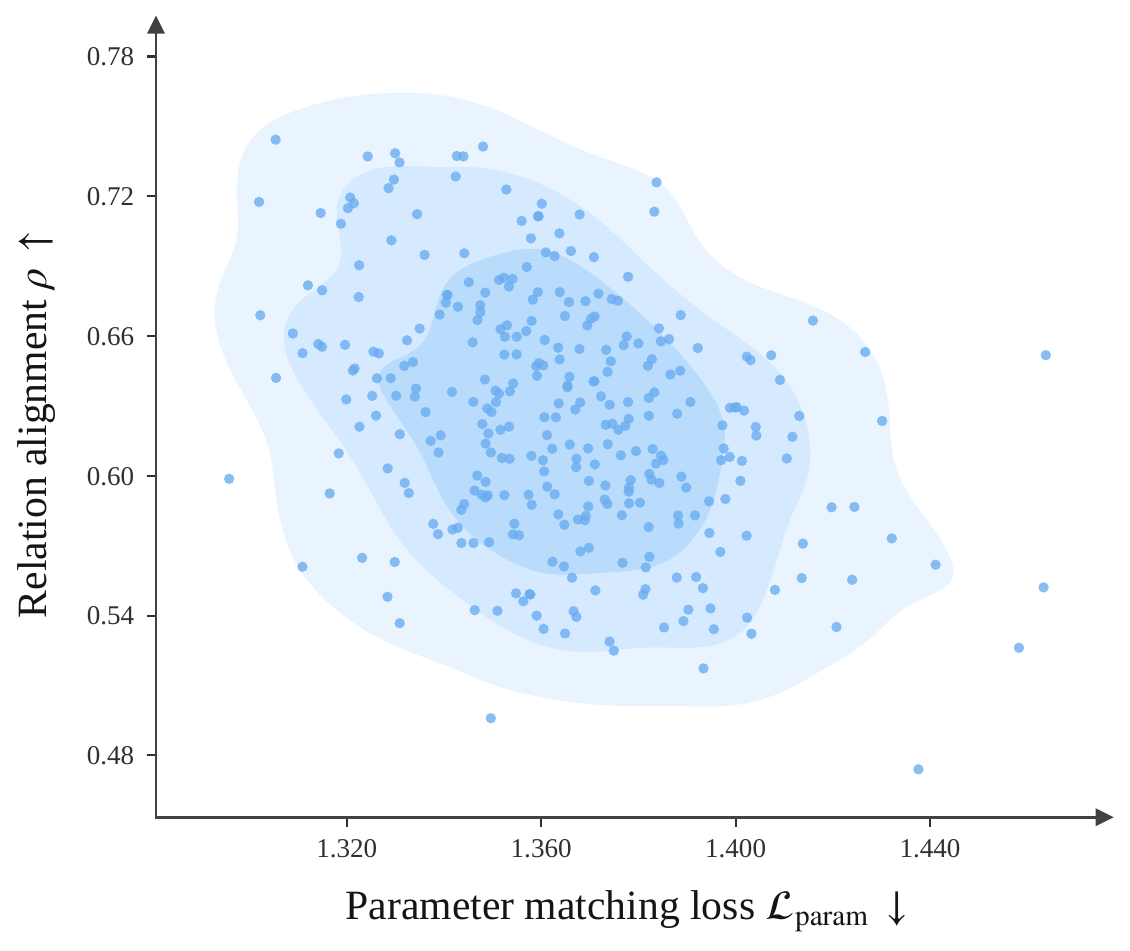}
    \caption{\textbf{Parameter--relation mismatch under BTM.}
Parameter-matching loss versus alignment with
teacher-induced cross-modal relation changes across
student updates.
Relation alignment improves with lower
parameter-matching loss on average, but varies
substantially among students with similar losses, indicating that parameter matching
is informative yet does not fully constrain
teacher-induced relation changes.}
    \label{fig:app_mismatch}
\end{figure}

\section{Additional Analysis of Parameter--Relation Mismatch}
\label{app:more_mismatch}

The goal of trajectory-based MDD is to reproduce
real-data training dynamics, including teacher-induced
changes in cross-modal relations. BTM pursues this goal
indirectly by matching the two modality branches
separately in parameter space, without explicitly
constraining their joint effects.
As shown in Figure~\ref{fig:app_mismatch}, relation alignment tends to improve as the parameter-matching loss decreases, indicating that parameter matching remains an informative and necessary constraint. MINT therefore retains this full-head parameter matching.
However, students with similar parameter-matching
losses can still exhibit markedly different alignment
with teacher-induced relation changes.
Thus, parameter error remains informative but does not fully determine how well relation changes are reproduced. Under approximate trajectory matching, minimizing parameter errors alone does not guarantee that student updates faithfully reproduce the cross-modal relation changes induced by real data.
This residual matters for downstream utility, since
higher relation alignment coincides with better
retrieval performance and retention of full-data
retrieval behavior
(Table~\ref{tab:mismatch_diagnostics} and
Figure~\ref{fig:Relation_Preservation}(b)).
Rather than replacing parameter matching or eliminating
this mismatch, MINT adds complementary supervision that
explicitly guides interaction transitions.

\section{Further Analysis of the Interaction Proxy}
\label{app:parameter_function_mismatch}

\noindent\textbf{Nonlinear Projectors and the Interaction Proxy.}
Section~\ref{sec:cross_modal_effects} uses linear projectors to reveal the joint
cross-modal interaction $W_I^\top W_T$ in image--text
similarity and its gradient. In practice, projection
heads contain additional nonlinear transformations.
For modality $m\in\{I,T\}$, let
$u_m=W_mh_m+b_m$ and $z_m=\mathcal{N}(q_m(u_m))$,
where $q_m$ denotes the remaining projection operations
and $\mathcal{N}$ denotes $\ell_2$ normalization.
Defining the input-dependent Jacobian
$J_m(u_m)=\partial z_m/\partial u_m$,
the image-side similarity gradient becomes
\begin{equation}
\frac{\partial s_{ij}}{\partial h_i^I}
=
W_I^\top J_I(u_i^I)^\top z_j^T.
\label{eq:nonlinear_interaction}
\end{equation}
Here, $z_j^T$ also depends on the text projector.
Thus, the joint influence of both projectors remains
relevant in nonlinear heads, but is mediated by
input-dependent transformations and normalization.

Directly supervising full-head relation changes requires
evaluating similarities on selected input features,
introducing dependence on their choice and additional
computation.
We therefore construct $\Psi(\theta)=W_I^\top W_T$
from modality-specific linear mappings of encoder features.
These mappings have a shared output dimension, allowing
the interaction proxy to be defined even when the encoder
feature dimensions differ.
Although subsequent nonlinear transformations may further
modify their joint effects, the proxy provides a lightweight,
input-independent signal for cross-modal interactions.
Moreover, teacher and student transitions share the same
starting checkpoint, ensuring a consistent parameterization
for interaction-transition matching.
Biases and other projection-head parameters remain covered
by full-head parameter matching, with the proxy serving only
as complementary guidance.
The improvements in full-head relation alignment and
retrieval reported in Figure~\ref{fig:Relation_Preservation}(a)
and Table~\ref{tab:mismatch_diagnostics} further support
its empirical effectiveness.

\noindent\textbf{Interaction-Transition Guidance Design Choices.}
MINT adopts two deliberate simplifications: using a
lightweight cross-modal interaction proxy and matching
only the directions of its transitions. We examine
whether incorporating additional interaction terms or
constraining transition magnitudes provides further benefits.

\textit{Interaction Proxy.}
While $\Psi=W_I^\top W_T$ captures the bilinear
cross-modal interaction, the normalization terms in
Eq.~\ref{eq:linear_similarity} also involve the
modality-specific Gram matrices
$G_I=W_I^\top W_I$ and $G_T=W_T^\top W_T$.
To assess whether these additional terms provide
complementary supervision, we further align their
transitions.
As shown in Table~\ref{tab:interaction_design},
Gram augmentation yields a marginal improvement on
MS-COCO but lower performance on Flickr30K, showing
no consistent benefit across datasets.
One possible explanation is that full-head parameter
matching already constrains the underlying projector
parameters, while the interaction proxy explicitly
targets their joint cross-modal effects.
We therefore adopt the simpler proxy without
additional Gram constraints.

\textit{Transition Matching Objective.}
Under severe data compression, limited synthetic pairs
may struggle to reproduce the exact magnitude of
teacher-induced interaction changes.
Magnitude-sensitive matching can therefore impose
an overly restrictive target, whereas directional
alignment allows flexibility in update magnitude
while preserving the intended interaction-change direction.
To examine this trade-off, we compare our directional
objective with
\begin{equation}
\mathcal{L}_{\mathrm{mag}}
=
\frac{\|\Delta\Psi_S-\Delta\Psi^*\|_F^2}
{\|\Delta\Psi^*\|_F^2}.
\label{eq:magnitude_matching}
\end{equation}
As shown in the Transition Objective rows of
Table~\ref{tab:interaction_design},
directional matching improves Mean Recall by 1.8 and
0.4 percentage points on MS-COCO and Flickr30K,
respectively.
These results support directional supervision as a
more flexible choice for preserving teacher-induced
interaction transitions under severe compression.

\begin{table}[t]
    \centering
    \caption{Design choices for interaction-transition guidance
    with 100 pairs, measured by Mean Recall (\%).
    Best results in each comparison are bold, and the
    MINT default is shaded.}
    \label{tab:interaction_design}
    \small
    \setlength{\tabcolsep}{5pt}
    \renewcommand{\arraystretch}{1.18}
    \newcommand{\designgroup}[2]{\multirow{2}{*}{\shortstack[l]{\textcolor{mainblue}{\textbf{#1}}\\[1pt]\textcolor{mainblue}{\textbf{#2}}}}}
    \newcommand{\mintcell}{\cellcolor{bestbg}}
    \resizebox{0.92\columnwidth}{!}{%
    \begin{tabular}{l|l|cc}
    \toprule
    Component & Variant & MS-COCO & Flickr30K \\
    \midrule
    \designgroup{Interaction}{Proxy}
    & \mintcell Linear (MINT)
    & \mintcell\metric{21.5}{0.2}
    & \mintcell\textbf{\metricbl{41.3}{0.3}} \\
    & $+$ Gram
    & \textbf{\metricbl{21.9}{0.1}}
    & \metric{40.3}{0.5} \\
    \midrule
    \designgroup{Transition}{Objective}
    & \mintcell Directional (MINT)
    & \mintcell\textbf{\metricbl{21.5}{0.2}}
    & \mintcell\textbf{\metricbl{41.3}{0.3}} \\
    & Magnitude
    & \metric{19.7}{0.1}
    & \metric{40.9}{0.1} \\
    \bottomrule
    \end{tabular}%
    }
\end{table}

\section{Analysis of Stage-Aligned Teacher Refinement}
\label{app:teacher_refinement}

\subsection{Stage-Aligned Teacher Averaging}
Teacher trajectories trained on the same dataset may
exhibit different local updates due to stochastic
optimization. Matching individual trajectories therefore
makes distillation supervision sensitive to
trajectory-specific variations.
To reduce this dependence, we average the start and
target checkpoints across $K$ experts at corresponding
training stages. The resulting parameter transition
satisfies
\begin{equation}
\bar{\theta}_{s+R}^{*}-\bar{\theta}_{s}^{*}
=
\frac{1}{K}\sum_{k=1}^{K}
\left(
\theta_{s+R}^{*,(k)}-\theta_s^{*,(k)}
\right).
\end{equation}
Thus, the refined target aggregates stage-aligned
parameter updates rather than relying on a single
stochastic trajectory.
The averaged endpoints provide a shared supervision
target for a single student unroll, reducing
dependence on individual expert trajectories.

\begin{table}[t]
    \centering
    \caption{Loss ensembling vs.\ parameter averaging on
    Flickr30K with 100 pairs. Agg.\ denotes the teacher aggregation strategy:
    loss ensembling (Loss) or parameter averaging (Param.).
    \bestkey{Best} results are shaded.}
    \label{tab:parameter_vs_loss}
    \footnotesize
    \setlength{\tabcolsep}{2.6pt}
    \renewcommand{\arraystretch}{1.12}
    \resizebox{\columnwidth}{!}{%
    \begin{tabular}{ll|ccc|ccc}
    \toprule
    \multirow{2}{*}{Base} & \multirow{2}{*}{Agg.}
    & \multicolumn{3}{c|}{Image Retrieval} & \multicolumn{3}{c}{Text Retrieval} \\
    \cmidrule(lr){3-5}\cmidrule(lr){6-8}
    & & R@1 & R@5 & R@10 & R@1 & R@5 & R@10 \\
    \midrule
    \multirow{2}{*}{Ours}
    & Loss
    & \metric{14.5}{0.2}
    & \metric{38.5}{0.4}
    & \metric{52.3}{0.3}
    & \metric{17.4}{0.3}
    & \metric{46.5}{0.4}
    & \metric{61.1}{0.5} \\
    & Param.
    & \cellcolor{bestbg}\textbf{\metricbl{15.3}{0.1}}
    & \cellcolor{bestbg}\textbf{\metricbl{40.5}{0.8}}
    & \cellcolor{bestbg}\textbf{\metricbl{54.2}{0.6}}
    & \cellcolor{bestbg}\textbf{\metricbl{20.7}{0.6}}
    & \cellcolor{bestbg}\textbf{\metricbl{51.3}{0.8}}
    & \cellcolor{bestbg}\textbf{\metricbl{65.5}{0.5}} \\
    \bottomrule
    \end{tabular}%
    }
\end{table}

\subsection{Performance Comparison with Loss Ensembling}
We compare stage-aligned parameter averaging with
loss ensembling, which incorporates multiple teacher
trajectories at a different stage of optimization.
Specifically, loss ensembling initializes separate
students from the corresponding expert checkpoints,
performs $K$ student unrolls on the same synthetic
dataset, and averages their parameter-matching losses:
\begin{equation}
\mathcal{L}_{\mathrm{ens}}
=
\frac{1}{K}\sum_{k=1}^{K}
\sum_{m\in\{I,T\}}
\frac{
\left\|
\hat{\theta}_{m,s+R'}^{(k)}
-
\theta_{m,s+R}^{*,(k)}
\right\|_2^2
}{
\left\|
\theta_{m,s+R}^{*,(k)}
-
\theta_{m,s}^{*,(k)}
\right\|_2^2
}.
\label{eq:loss_ensemble}
\end{equation}
In contrast, parameter averaging aggregates the
stage-aligned teacher checkpoints before performing
a single student unroll.
These strategies are generally not equivalent because
student optimization depends nonlinearly on its initialization.
While loss ensembling retains trajectory-specific variations
by matching individual experts separately, parameter averaging
aggregates stage-aligned teacher updates before student
unrolling, reducing sensitivity to stochastic variations
and providing a more stable and coherent supervision target.
We compare parameter averaging with loss ensembling on Flickr30K under the
100-pair setting.
All other settings are kept fixed except the aggregation strategy.
The results are reported in
Table~\ref{tab:parameter_vs_loss}. Ours with
parameter averaging achieves 15.3 IR@1 and 20.7 TR@1, compared with 14.5 and
17.4 for Ours with loss ensembling, and performs better on all six retrieval
metrics. These
results support averaging stage-aligned teacher parameters before student
unrolling, which provides a more coherent supervision target than averaging
losses over separately unrolled trajectories.

\subsection{Construction of Interaction-Transition Targets}

To stay consistent with $\mathcal{L}_{\mathrm{BTM}}$, which matches the
stage-aligned averaged teacher checkpoints, we construct the
interaction target from the same endpoints:
\begin{equation}
\Delta\Psi_{\mathrm{param}}
=
\Psi(\bar{\theta}_{s+R}^{*})
-
\Psi(\bar{\theta}_{s}^{*}).
\end{equation}
An alternative is to directly average individual experts'
interaction transitions:
\begin{equation}
\Delta\Psi_{\mathrm{avg}}
=
\frac{1}{K}\sum_{k=1}^{K}
\left[
\Psi(\theta_{s+R}^{*,(k)})
-
\Psi(\theta_s^{*,(k)})
\right].
\end{equation}
Although these constructions are generally not equivalent
due to the bilinear nature of $\Psi$, our choice ensures
that parameter matching and interaction-transition guidance
refer to the same averaged teacher transition.
As shown in Table~\ref{tab:interaction_targets_500},
the two constructions achieve comparable retrieval
performance, with neither consistently outperforming
the other across datasets.
We therefore adopt $\Delta\Psi_{\mathrm{param}}$,
which keeps the interaction target consistent with
parameter matching without sacrificing performance.

\begin{table}[t]
    \centering
    \caption{Comparison of interaction-transition targets with 500 pairs.
    $\Delta\Psi_{\mathrm{param}}$ (MINT) is computed from averaged teacher parameters,
    while $\Delta\Psi_{\mathrm{avg}}$ averages per-expert transitions.
    F30K denotes Flickr30K.
    \bestkey{Best} results are shaded.}
    \label{tab:interaction_targets_500}
    \footnotesize
    \setlength{\tabcolsep}{2.6pt}
    \renewcommand{\arraystretch}{1.12}
    \newcommand{\tabrowstrut}{\rule[-1.0ex]{0pt}{3.2ex}}
    \newcommand{\rotdata}[1]{\rotatebox[origin=c]{90}{\makebox[0pt]{\scriptsize #1}}}
    \resizebox{\columnwidth}{!}{%
    \begin{tabular}{cl|ccc|ccc}
    \toprule
    \multirow{2}{*}{Data} & \multirow{2}{*}{Target}
    & \multicolumn{3}{c|}{Image Retrieval} & \multicolumn{3}{c}{Text Retrieval} \\
    \cmidrule(lr){3-5}\cmidrule(lr){6-8}
    & & R@1 & R@5 & R@10 & R@1 & R@5 & R@10 \\
    \midrule
    \multirow{2}{*}{\rotdata{F30K}}
    & \tabrowstrut$\Delta\Psi_{\mathrm{param}}$
    & \cellcolor{bestbg}\textbf{\metricbl{18.1}{0.2}}
    & \cellcolor{bestbg}\textbf{\metricbl{44.8}{0.5}}
    & \cellcolor{bestbg}\textbf{\metricbl{58.0}{0.3}}
    & \cellcolor{bestbg}\textbf{\metricbl{26.9}{0.9}}
    & \metric{57.0}{1.2}
    & \cellcolor{bestbg}\textbf{\metricbl{70.9}{0.8}} \\
    & \tabrowstrut$\Delta\Psi_{\mathrm{avg}}$
    & \metric{17.9}{0.1}
    & \metric{44.5}{0.5}
    & \metric{57.7}{0.5}
    & \cellcolor{bestbg}\textbf{\metricbl{26.9}{0.7}}
    & \cellcolor{bestbg}\textbf{\metricbl{57.5}{0.3}}
    & \metric{70.2}{0.5} \\
    \midrule
    \multirow{2}{*}{\rotdata{COCO}}
    & \tabrowstrut$\Delta\Psi_{\mathrm{param}}$
    & \metric{8.6}{0.3}
    & \metric{25.6}{0.6}
    & \metric{37.8}{0.4}
    & \metric{10.7}{0.6}
    & \cellcolor{bestbg}\textbf{\metricbl{30.4}{0.5}}
    & \cellcolor{bestbg}\textbf{\metricbl{43.2}{0.8}} \\
    & \tabrowstrut$\Delta\Psi_{\mathrm{avg}}$
    & \cellcolor{bestbg}\textbf{\metricbl{8.7}{0.0}}
    & \cellcolor{bestbg}\textbf{\metricbl{25.8}{0.1}}
    & \cellcolor{bestbg}\textbf{\metricbl{38.1}{0.2}}
    & \cellcolor{bestbg}\textbf{\metricbl{10.9}{0.3}}
    & \metric{30.3}{0.6}
    & \metric{43.1}{1.0} \\
    \bottomrule
    \end{tabular}%
    }
\end{table}

\section{Details of the Mismatch Analysis}
\label{app:mismatch_analysis}

\noindent\textbf{Definition of the BTM baseline.}
Throughout the main paper and this supplementary material,
BTM denotes RepBlend~\citep{zhang2025modalitycollapserepresentationsblending_arxiv2025}
without its representation blending: it follows the same
projection-head trajectory-matching pipeline and training
configuration as RepBlend, and differs only in that no
mixup is applied to the student representations.

\noindent\textbf{Cross-Modal Relation Alignment.}
To evaluate relation preservation beyond the interaction proxy,
we compute image--text similarities on fixed held-out samples
using the complete embedding maps, including the frozen encoders
and full nonlinear projection heads, with $\ell_2$ normalization:
\begin{equation}
S_{ij}(\theta)=
\frac{
\langle F_I(x_i;\theta_I), F_T(t_j;\theta_T)\rangle
}{
\lVert F_I(x_i;\theta_I)\rVert_2
\lVert F_T(t_j;\theta_T)\rVert_2
}.
\end{equation}
We define relation alignment between two matrices $A$ and $B$
as the average Frobenius cosine similarity after row-wise
and column-wise centering:
\begin{equation}
\mathcal{A}(A,B)=
\frac{1}{2}\sum_{d\in\{r,c\}}
\frac{\langle C_d(A),C_d(B)\rangle_F}
{\lVert C_d(A)\rVert_F\lVert C_d(B)\rVert_F},
\end{equation}
where $C_r$ and $C_c$ denote the respective centering operations.
We use this measure to evaluate relation preservation both
during distillation and after training on distilled data:
\begin{equation}
\begin{aligned}
\rho &= \mathcal{A}(\Delta S_S,\Delta S_T),\\
\rho_{\mathrm{final}} &=
\mathcal{A}(S(\theta_{\mathrm{dist}}),S(\theta_{\mathrm{full}})).
\end{aligned}
\end{equation}
Here, $\Delta S_T=S(\theta_{s+R}^{*})-S(\theta_s^{*})$
and $\Delta S_S=S(\hat{\theta}_{s+R'})-S(\theta_s^{*})$
measure relation changes from the same teacher starting state,
while $\theta_{\mathrm{full}}$ denotes the final checkpoint
of a common full-data reference model.
The two metrics are reported in
Figure~\ref{fig:Relation_Preservation}(a) and
Table~\ref{tab:mismatch_diagnostics}, respectively.
Importantly, both metrics evaluate actual cross-modal
similarities produced by the full projection heads,
rather than the interaction proxy $\Psi$ optimized during
distillation, and neither is used as a training objective.

\section{Results on Other Architectures}
\label{supp:other_architecture}

To further evaluate the applicability of MINT beyond
the default NFNet+BERT setting, we conduct additional
experiments using frozen DINOv2 image and BGE text
encoders, while optimizing the modality-specific
projection heads.
Following the evaluation protocol of
RepBlend~\citep{zhang2025modalitycollapserepresentationsblending_arxiv2025},
Table~\ref{tab:alternative_encoders} compares MINT with
BTM and RepBlend under this setting.
MINT consistently outperforms both baselines across
all six retrieval metrics.

\begin{table}[t]
    \centering
    \caption{Flickr30K retrieval with frozen DINOv2 and BGE encoders
    under the 100-pair budget.
    \bestkey{Best} and \secondkey{second-best} results are shaded.}
    \label{tab:alternative_encoders}
    \footnotesize
    \setlength{\tabcolsep}{2.6pt}
    \renewcommand{\arraystretch}{1.12}
    \resizebox{\columnwidth}{!}{%
    \begin{tabular}{l|ccc|ccc}
    \toprule
    \multirow{2}{*}{Method}
    & \multicolumn{3}{c|}{Image Retrieval} & \multicolumn{3}{c}{Text Retrieval} \\
    \cmidrule(lr){2-4}\cmidrule(lr){5-7}
    & R@1 & R@5 & R@10 & R@1 & R@5 & R@10 \\
    \midrule
    BTM
    & \metric{35.4}{0.3}
    & \metric{66.8}{0.4}
    & \metric{77.7}{0.1}
    & \metric{46.3}{1.2}
    & \metric{77.4}{0.8}
    & \cellcolor{secondbg}\metric{87.0}{0.2} \\
    RepBlend
    & \cellcolor{secondbg}\metric{37.7}{0.7}
    & \cellcolor{secondbg}\metric{68.5}{0.2}
    & \cellcolor{secondbg}\metric{78.8}{0.2}
    & \cellcolor{secondbg}\metric{46.8}{0.5}
    & \cellcolor{secondbg}\metric{77.9}{1.0}
    & \metric{86.1}{0.2} \\
    MINT
    & \cellcolor{bestbg}\textbf{\metricbl{39.8}{0.3}}
    & \cellcolor{bestbg}\textbf{\metricbl{71.5}{0.3}}
    & \cellcolor{bestbg}\textbf{\metricbl{81.4}{0.2}}
    & \cellcolor{bestbg}\textbf{\metricbl{51.4}{0.3}}
    & \cellcolor{bestbg}\textbf{\metricbl{80.0}{0.4}}
    & \cellcolor{bestbg}\textbf{\metricbl{89.1}{0.7}} \\
    \bottomrule
    \end{tabular}%
    }
\end{table}

\section{Visualization}
\begin{figure*}[!t]
    \centering
    \includegraphics[width=0.9\textwidth]{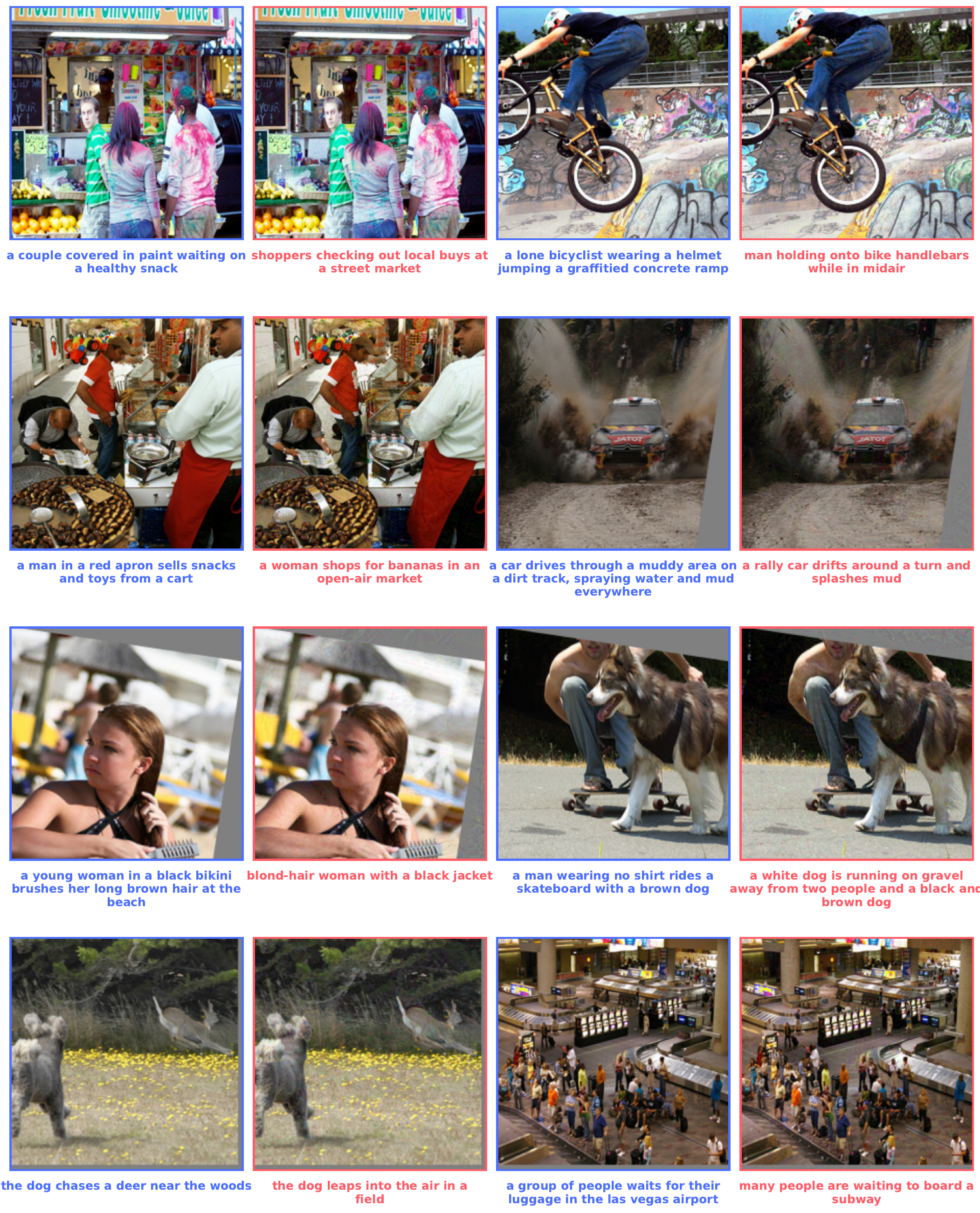}
    \caption{Original (blue) and distilled (red) image-text
    pairs on Flickr30K.}
    \label{fig:visualization_flickr30k}
\end{figure*}

\begin{figure*}[!t]
    \centering
    \includegraphics[width=0.9\textwidth]{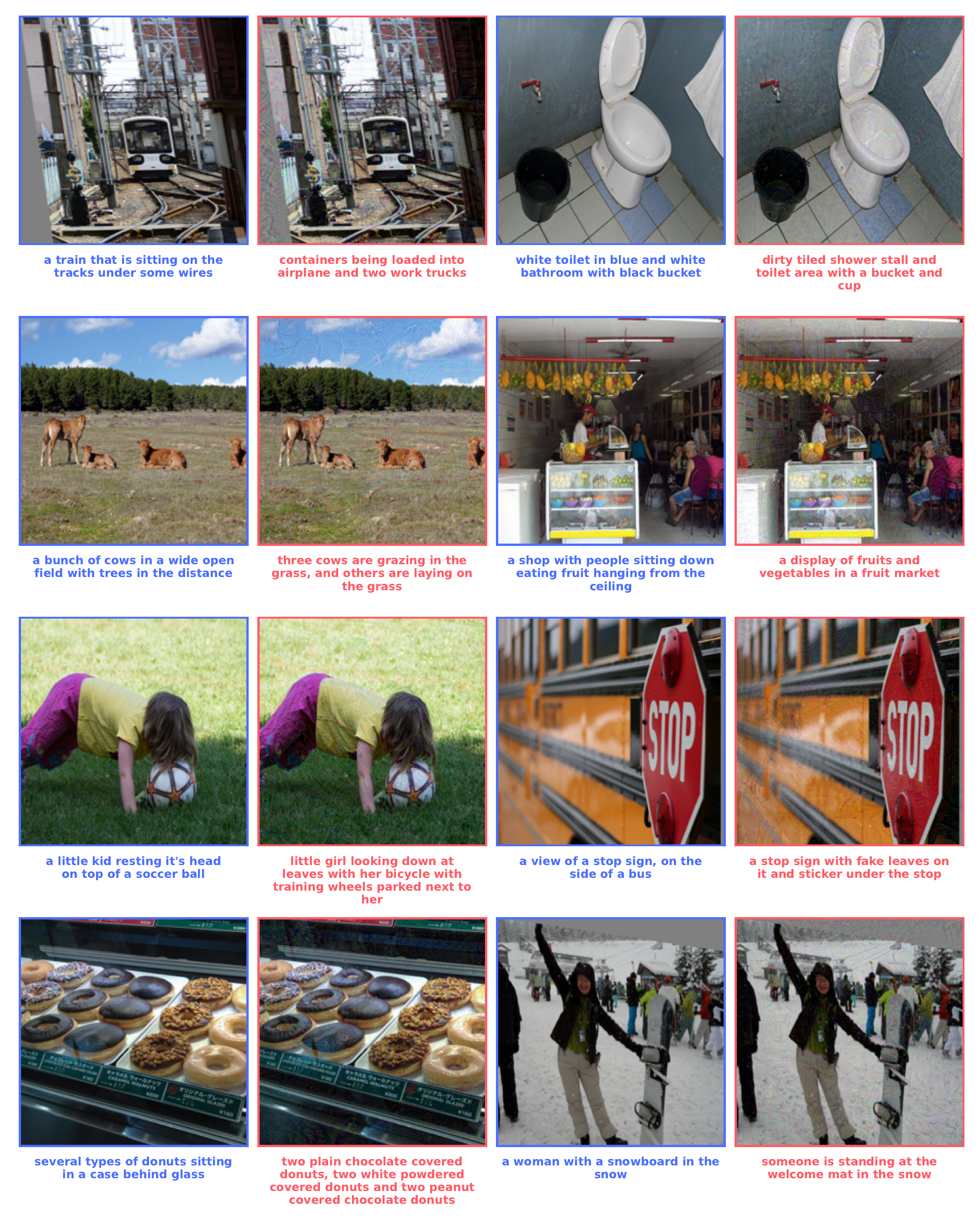}
    \caption{Original (blue) and distilled (red) image-text
    pairs on MS-COCO.}
    \label{fig:visualization_coco}
\end{figure*}

Here we provide qualitative visualizations of the distilled image-text pairs.
Figures~\ref{fig:visualization_flickr30k} and~\ref{fig:visualization_coco} compare original and distilled
samples on Flickr30K and MS-COCO, respectively. Since the distilled texts are
optimized in the embedding space, we represent each distilled text embedding
by its nearest sentence in the original training set for readability, following
MTT-VL~\citep{wu2024visionlanguage}.

\section{LLM Usage Statement}
\label{app:llm_usage}
The disclosure in Section~\ref{sec:llm_statement} applies to both the main paper and the supplementary material.
Claude (Anthropic) and Codex (OpenAI) were used to polish the
language of author-written text and to format tables and \LaTeX{}
source files. The authors take full
responsibility for the accuracy, originality, and integrity of the paper.

\end{document}